\documentclass[letterpaper]{article}
\usepackage[preprint]{aaai2027}
\usepackage[hyphens]{url}
\usepackage{graphicx}
\usepackage{natbib}
\usepackage{caption}
\usepackage{amsmath}
\usepackage{amsfonts}
\usepackage{amssymb}
\usepackage{booktabs}
\usepackage{tabularx}
\usepackage{array}
\usepackage{xcolor}
\usepackage{algorithm}
\usepackage{algorithmic}
\usepackage{newfloat}
\usepackage{listings}
\usepackage[most]{tcolorbox}
\DeclareCaptionStyle{ruled}{labelfont=normalfont,labelsep=colon,strut=off}
\floatstyle{ruled}
\newfloat{listing}{tb}{lst}{}
\floatname{listing}{Listing}

\title{Structure-Aware Evolution for Controllable Scientific Hypothesis Generation}
\author{
    Pengfei Qian\textsuperscript{\rm 1,2},
    Xiaoying Le\textsuperscript{\rm 1,2},
    Huanxi Liu\textsuperscript{\rm 1,2},
    Li Xiaoling\textsuperscript{\rm 1},\\
    Qian Liu\textsuperscript{\rm 3},
    Feng Dawei\textsuperscript{\rm 1,2}\thanks{*Corresponding author.},
    Bo Ding\textsuperscript{\rm 1,2}\thanks{*Corresponding author.},\\
    Yuanzhao Zhai\textsuperscript{\rm 1,2}\thanks{*Corresponding author.}
}
\affiliations{
    \textsuperscript{\rm 1}College of Computer Science and Technology, National University of Defense Technology, China\\
    \textsuperscript{\rm 2}State Key Laboratory of Complex \& Critical Software Environment, China\\
    \textsuperscript{\rm 3}Hunan Institute of Advanced Technology, China\\
    pengfeiqian@nudt.edu.cn, lexy@nudt.edu.cn, yuanzhaozhai@nudt.edu.cn, dafeng@nudt.edu.cn,\\
    liuhuanxi18@nudt.edu.cn, lixiaoling@nudt.edu.cn, liuqiantx1221@163.com
}

\begin{document}

\maketitle

\begin{abstract}
Large language models have shown promise in scientific hypothesis generation, yet most methods generate hypotheses as free-form text, limiting controllability and interpretability. We propose Structure-Aware Hypothesis Evolution, a framework that organizes source-paper reasoning into Target, Strategy, Method, Result, and Heuristic components, and uses heuristic guidance to evolve structured Target--Strategy--Method--Result hypotheses. We further introduce \textsc{HSRC-5000}, a full-document materials-science corpus with reasoning-component annotations, and construct the Hierarchical Scientific Reasoning Graph to support structured hypothesis evolution in materials discovery. Experiments show that our method outperforms retrieval-based, graph-retrieval, evaluation-only, chemistry-domain, and AI-scientist baselines under both multi-LLM and human evaluation. The results demonstrate that explicit reasoning structures enable more controllable, interpretable, and scientifically grounded hypothesis generation for materials-science discovery.
\end{abstract}

\section{Introduction}

Scientific hypothesis generation is a fundamental driver of scientific discovery, as it defines the questions to be explored, organizes prior knowledge into testable conjectures, and determines the direction of subsequent validation. 
LLMs have shown growing promise in scientific idea and hypothesis generation. For example, SI et al.~\citep{ICLR2025_ea94957d} demonstrated that model-generated research ideas can achieve novelty levels comparable to those proposed by human researchers. Related studies have explored LLM-driven hypothesis generation across diverse domains, including the social sciences~\citep{zhou2024hypothesisgenerationlargelanguage}, nanobody design~\citep{Swanson2025}, algorithm optimization~\citep{novikov2025alphaevolvecodingagentscientific}, and automated research workflows~\citep{weng2025cycleresearcherimprovingautomatedresearch}.

Despite this progress, most existing approaches still formulate scientific hypothesis generation as a text generation problem. A hypothesis is usually represented as a free-form proposal, and refinement is performed through retrieval augmentation, iterative prompting, sampling, ranking, or evolutionary operations over natural language. This formulation has two key limitations. First, it entangles the research target, scientific rationale, method, and expected outcome into a single textual sequence, making it difficult to inspect or modify one component without affecting the others. Second, holistic text-level operations may improve fluency or surface novelty, but they provide limited control over whether the proposed method supports the strategy, whether the expected result follows from the method, or whether the overall hypothesis remains scientifically coherent.

This modeling limitation is further reinforced by a data limitation. Most available resources for hypothesis generation emphasize titles, abstracts, or flattened document text, providing limited access to the full reasoning process behind experimental design, procedural choices, empirical findings, and transferable insights. As a result, existing systems lack both the representation and the supervision needed to generate hypotheses grounded in explicit scientific logic.

To address these challenges, we propose a structured, multi-dimensional framework for scientific hypothesis generation. We introduce the Hierarchical Scientific Reasoning Chain (HSRC), which formalizes source-paper reasoning into five interdependent components: \textit{Target}, \textit{Strategy}, \textit{Method}, \textit{Result}, and \textit{Heuristic}. The first four components define the generated hypothesis, while Heuristic provides transferable guidance for its evolution. Based on this framework, we make three primary contributions:

\paragraph{First,} we introduce the \textbf{Hierarchical Scientific Reasoning Chain (HSRC)}, a structured methodology for modeling source-paper reasoning as interdependent components. Based on this methodology, we construct \textbf{HSRC-5000}, a large-scale full-document dataset that decomposes over 5{,}000 research articles into explicit components of \textit{Target}, \textit{Strategy}, \textit{Method}, \textit{Result}, and \textit{Heuristic}. This dataset fills a critical gap in existing resources, which typically lack fine-grained representations of experimental reasoning, procedural decisions, and result interpretation.

\paragraph{Second,} we construct the \textbf{Hierarchical Scientific Reasoning Graph (HSRG)}, a heterogeneous knowledge graph that integrates HSRC reasoning chains through shared scientific entities. This representation enables hypothesis generation as structured reasoning over both intra-paper reasoning dependencies and inter-paper entity connections.

\paragraph{Third,} we propose \textbf{Structure-Aware Hypothesis Evolution (SAHE)}, a dimension-aware hypothesis generation framework that explicitly operates over individual reasoning dimensions. By applying constrained variation operators within each dimension, SAHE preserves cross-component consistency while enabling controlled exploration of the hypothesis space.

Experiments on HSRC-5000 show that explicitly modeling scientific reasoning structure yields substantial improvements in hypothesis quality, outperforming retrieval-based, graph-retrieval, evaluation-only, chemistry-domain, and AI-scientist baselines under both multi-LLM judging and human evaluation. These results show that the proposed framework transforms hypothesis generation from unstructured text production into a controllable and interpretable component-level search process.

\section{Related Work}

Recent advances in Large Language Models (LLMs) have enabled a common pipeline for automated scientific hypothesis generation, typically involving external knowledge retrieval, hypothesis generation with iterative refinement, and LLM-based evaluation or ranking~\citep{zhou2024hypothesisgenerationlargelanguage,ICLR2025_ea94957d}. While task-specific designs vary, most existing systems operate primarily at the level of natural language text, with limited explicit modeling of the underlying scientific reasoning structure. We review representative approaches below; a case analysis of text-level hypothesis generation is provided in the supplementary material, Section B.

\subsection{Knowledge Retrieval for Hypothesis Generation}

Access to relevant domain knowledge is essential for hypothesis generation. Most existing systems rely on document- or passage-level retrieval. For example, MOOSE-Chem~\citep{yang2025moosechemlargelanguagemodels} retrieves chemistry literature through sliding-window filtering, while Si et al.~\citep{ICLR2025_ea94957d} use RAG with iterative re-ranking. Other systems, such as AlphaEvolve~\citep{novikov2025alphaevolvecodingagentscientific} and CycleResearcher~\citep{weng2025cycleresearcherimprovingautomatedresearch}, also incorporate retrieval to expand candidate solution spaces.

Beyond text retrieval, structured representations have been explored for knowledge access. KG-CoI~\citep{xiong2024improvingscientifichypothesisgeneration} models relations among scientific concepts, GraphRAG~\citep{edge2025localglobalgraphrag} organizes retrieved knowledge through graph-based local-to-global summarization, and multi-agent systems such as Virtual Lab~\citep{Swanson2025} use entity-level structures for coordination. However, these structures mainly support retrieval, or summarization, rather than explicitly modeling the internal reasoning components of a hypothesis. 

\subsection{Hypothesis Generation and Iteration}

For hypothesis generation and iteration, evolutionary and sampling-based strategies are widely adopted. MOOSE-Chem and AlphaEvolve~\citep{novikov2025alphaevolvecodingagentscientific} employ genetic algorithms or MAP-Elites-style methods, iteratively modifying hypotheses via mutation and crossover. These operators, however, are typically applied directly to unstructured text, without explicit awareness of dependencies among different reasoning components, making it difficult to preserve causal consistency.

Alternative approaches emphasize large-scale sampling and filtering. SI et al.~\citep{ICLR2025_ea94957d} generate extensive candidate sets followed by semantic deduplication and ranking, while Zhou et al.~\citep{zhou2024hypothesisgenerationlargelanguage} treat hypothesis generation as a text generation task guided by LLM-based evaluation. Although effective for broad exploration, these methods remain largely quantity-driven and do not explicitly optimize individual reasoning components.

More structured efforts, including knowledge-grounded modeling and chain-based reasoning, attempt to incorporate specific reasoning patterns, and multi-agent systems~\citep{Swanson2025,xu2025advancingaiscientistunderstandingmultiagent} further enhance task decomposition. Nevertheless, hypothesis generation in these approaches is still predominantly realized through holistic text production, limiting interpretability and control at the level of scientific reasoning structure.

Overall, existing methods either emphasize exploration over structure or rely on implicit representations of reasoning, highlighting the need for explicit, dimension-aware modeling of scientific reasoning to support more reliable and interpretable hypothesis generation.

\section{HSRC-5000: A Structured Corpus for Scientific Hypothesis Generation}
\label{sec:dataset}

To address the lack of fine-grained datasets for scientific hypothesis generation, we construct \textsc{HSRC-5000}, a full-document-level corpus derived from complete materials science research articles. Unlike abstract-level or flattened textual resources, \textsc{HSRC-5000} preserves structural signals of scientific problem formulation, experimental design, empirical findings, and transferable design insights. The dataset is organized around the Hierarchical Scientific Reasoning Chain (HSRC), which will be formally introduced in the next section. Detailed construction procedures, annotation validation, dataset statistics, entity analyses, and retrieval-test comparisons are provided in the supplementary material, Section C.

\paragraph{Data collection and filtering.}
We collected 10,213 materials science papers published between 1991 and 2026 from authoritative academic databases, including Web of Science and Crossref. To ensure scientific quality and domain relevance, we retained papers from JCR Q1 or Q2 journals, filtered out papers only marginally related to materials science using an LLM-based relevance classifier, and kept papers with sufficient experimental or methodological detail for structured reasoning-chain extraction. Bibliographic metadata were normalized through DOI-based Crossref queries. After filtering, the final corpus contains 5,460 high-quality papers from 480 journals.

\paragraph{Reasoning-chain extraction and validation.}
We first converted PDF papers into high-fidelity Markdown using MinerU~\citep{wang2024mineruopensourcesolutionprecise}, followed by document cleaning to remove citation markers, formatting noise, and non-textual artifacts. We then extracted structured reasoning chains from each full paper according to five HSRC dimensions: \textbf{Target}, \textbf{Strategy}, \textbf{Method}, \textbf{Result}, and \textbf{Heuristic}. To improve reliability, initial extraction was performed by Gemini-3-Flash and cross-checked by DeepSeek-V3.2. We additionally sampled 300 extracted chains for manual verification by one chemistry-trained graduate student; the dimension-level extraction scores for \(T/S/M/R/U\) all exceeded 85\%, and no major errors were observed.

\paragraph{Missing information, entities, and temporal split.}
To avoid speculative completion, the extractor outputs \texttt{Insufficient Information} when a dimension cannot be reliably inferred from the source paper. The proportion of such labels is below 5\% for each dimension, and samples with missing information in two or more dimensions are manually removed. We also extract and deduplicate material-related entities, which are later used as entity nodes in HSRG. For evaluation, we split the corpus temporally: 5,407 papers published before 2025 form the retrieval corpus, while 53 papers randomly sampled from papers published in or after 2025 are held out as test problems. To keep the evaluation fair, each test problem is paired with a manually constructed research question derived from the paper's problem setting rather than its solution details. This time-aware partition reduces the risk of information leakage and simulates a realistic setting where models use historical literature to generate hypotheses for emerging research directions.

\section{Methodology}

\subsection{Theoretical Foundation: From Cognitive Inquiry to HSRC}

Classical cognitive theories model scientific problem solving as a reflective process involving problem perception, hypothesis formation, reasoning, and empirical validation. Dewey's account of reflective thinking emphasizes the progression from an indeterminate problem situation to hypothesis formation and testing, while Pólya's problem-solving framework describes the process through understanding the problem, devising a plan, carrying out the plan, and reflecting on the result~\citep{dewey1933how,polya1945how}. These perspectives motivate our view that scientific hypotheses should be represented not only as final claims, but also as structured reasoning processes that connect goals, strategies, methods, results, and reusable heuristics.

Based on these insights, we use a hierarchical scientific reasoning chain (HSRC) to represent the scientific reasoning extracted from each source paper. Each paper \(p\) is encoded as:
\begin{equation}
    \mathbf{z}_p = \langle T_p, S_p, M_p, R_p, U_p \rangle,
    \label{eq:hsrc_tuple}
\end{equation}
where \(T\), \(S\), \(M\), \(R\), and \(U\) denote \textbf{Target}, \textbf{Strategy}, \textbf{Method}, \textbf{Result}, and \textbf{Heuristic}, respectively. We use \(U\) for the heuristic component to avoid overloading \(H\) as both a hypothesis and a Heuristic symbol.

Each component addresses a distinct scientific question. \textbf{Target} (\(T\)) asks \textit{what research objective is pursued}, corresponding to Pólya's ``understand the problem''. It defines the motivation, performance metrics, and application context. \textbf{Strategy} (\(S\)) asks \textit{what principles guide the study}, corresponding to ``devise a plan''. It represents high-level scientific intuition or design philosophy, such as interface engineering or band-gap tuning. \textbf{Method} (\(M\)) asks \textit{how the plan is executed}, corresponding to ``carry out the plan''. It includes experimental parameters, synthesis procedures, and characterization techniques. \textbf{Result} (\(R\)) asks \textit{what outcomes are obtained}, corresponding to empirical validation. It provides quantitative feedback and mechanistic explanations. \textbf{Heuristic} (\(U\)) asks \textit{what transferable insights emerge}, corresponding to reflection. It captures generalizable heuristics and design principles.

This formalization transforms hypothesis generation from holistic text production into structured reasoning over explicit components, enabling search, comparison, and evolution at the component level.

\subsection{Hierarchical Scientific Reasoning Graph (HSRG)}

Scientific breakthroughs often arise from integrating knowledge across multiple studies. To capture this process, we construct a Hierarchical Scientific Reasoning Graph (HSRG) that unifies paper-level reasoning chains into a heterogeneous knowledge graph. Existing research and materials-science knowledge graphs commonly organize scholarly artifacts, contributions, or material-property-method relations as machine-actionable triples~\citep{jaradeh2019openresearchknowledgegraph,Venugopal2024MatKGAA}. HSRG instead emphasizes how scientific reasoning unfolds within and across papers: it represents both process-level reasoning and cross-paper semantic connections. Specifically, HSRG couples two levels of representation. At the \textbf{reasoning-chain level}, each paper \(p\) forms an independent directed HSRC chain \(T_p \rightarrow S_p \rightarrow M_p \rightarrow R_p \rightarrow U_p\), which preserves the dependencies among reasoning components within that paper. At the \textbf{semantic-entity level}, materials, applications, methods, and instruments extracted from each paper are grounded to the corresponding HSRC components, while deduplicated entity nodes are shared across papers. Component--entity grounding edges couple the two levels. Cross-paper alignment is therefore performed at two granularities: dimension-constrained semantic links align comparable HSRC components, whereas shared entity nodes connect paper-specific chains through common scientific concepts. This design preserves each paper's internal reasoning chain while enabling fine-grained cross-paper alignment at both the reasoning-component and entity levels.

\begin{figure}[t]
  \centering
  \includegraphics[width=0.78\columnwidth]{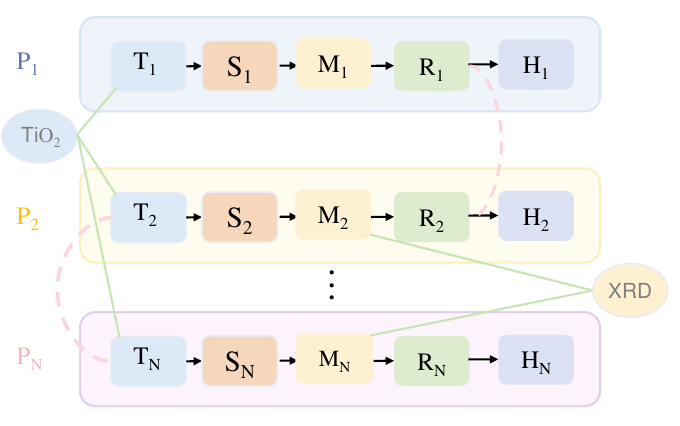}
  \caption{HSRG preserves a paper-specific \(T\)-\(S\)-\(M\)-\(R\)-\(U\) reasoning chain for each study and connects these chains through dimension-matched component similarities and shared scientific entities.}
  \label{fig:hsrg}
\end{figure}

\begin{figure*}[t]
  \centering
  \includegraphics[width=0.76\textwidth]{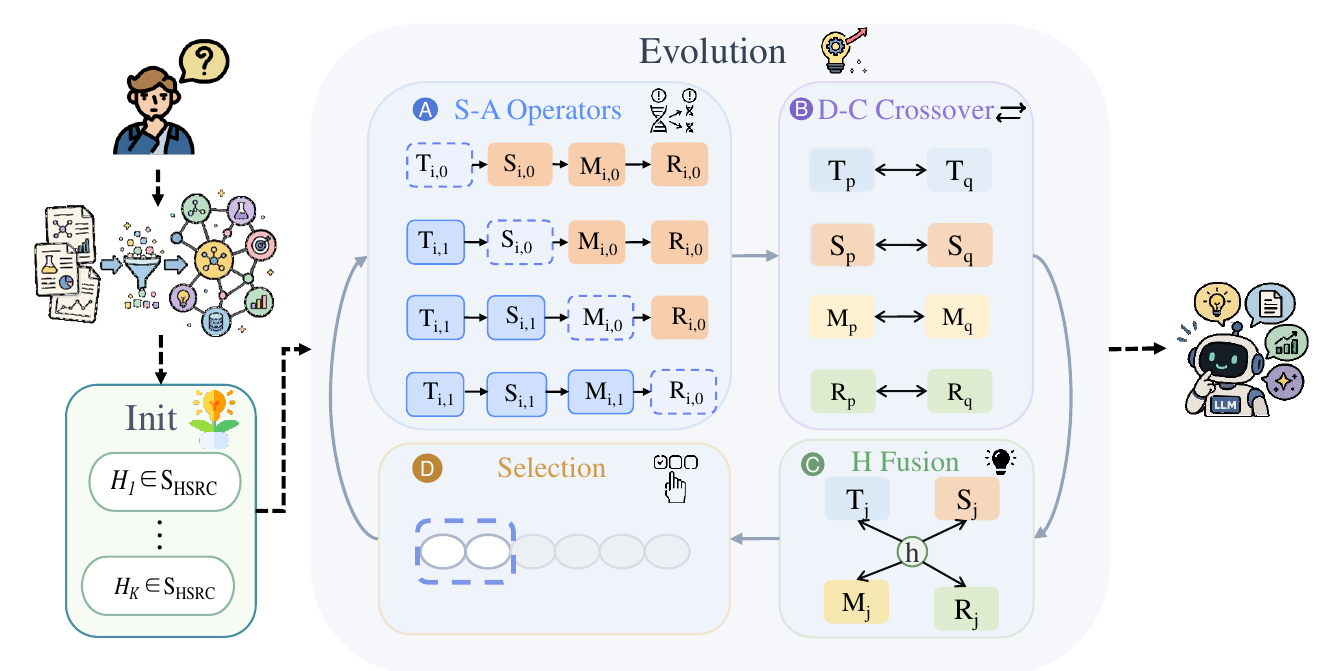}
  \caption{Structure-Aware Hypothesis Evolution (SAHE) initializes hypotheses from HSRG retrieval and evolves them through dimension-specific operators, constrained crossover, heuristic fusion, and selection.}
  \label{fig:sahe_pipeline}
\end{figure*}

Figure~\ref{fig:hsrg} illustrates the structure of HSRG, and Figure~\ref{fig:sahe_pipeline} shows how SAHE uses HSRG retrieval for structure-aware hypothesis evolution.

\paragraph{Graph construction.}
HSRG is constructed by combining entity grounding with reasoning-chain alignment. 
For entity grounding, we create entity nodes from the deduplicated entities in HSRC-5000, including materials, applications, experimental methods, and instruments. 
Reasoning components are linked to the entities they mention, allowing papers to be connected when they share related materials, applications, methods, or instruments. 
These entity links provide cross-paper anchors for retrieving relevant evidence beyond surface-level textual similarity.

For reasoning-chain alignment, each HSRC component is encoded using MatSciBERT~\citep{gupta_matscibert_2022}. 
We then induce semantic similarity edges by computing cosine similarity between components from the same reasoning dimension. 
This dimension-constrained alignment ensures that Target nodes are compared with Target nodes, Strategy nodes with Strategy nodes, and so on, yielding a sparse graph over comparable reasoning units.

Given a research question \(q\), HSRG returns relevant seed papers, dimension-specific neighborhoods \(\mathcal{N}_d(q)\) for HSRC components, and entity-linked material neighborhoods \(\mathcal{N}_{\mathrm{mat}}(q)\). 
These neighborhoods provide structured evidence for SAHE, supporting initialization, dimension-aware mutation, material-specific inspiration, crossover, and heuristic-guided fusion.

\subsection{Structure-Aware Hypothesis Evolution (SAHE)}
\label{sec:sahe}

We model hypothesis generation as a constrained multi-criteria search over the HSRC-induced space \(\mathcal{S}_{\mathrm{HSRC}}\). A generated hypothesis is represented by the instantiated reasoning path \(I=(T\rightarrow S\rightarrow M\rightarrow R)\), while the Heuristic component \(U\) provides a high-level control signal rather than a mandatory output field. Let \(\mathcal{D}=\{\mathrm{ins},\mathrm{nov},\mathrm{sig},\mathrm{des}\}\) denote the four evaluation dimensions. SAHE optimizes:
\begin{equation}
I^{\star}
\in
\operatorname*{arg\,max}_{\substack{I\in\mathcal{S}_{\mathrm{HSRC}}\\C_{\mathrm{str}}(I,U)=1}}
\frac{1}{4}\sum_{d\in\mathcal{D}}\phi_d(I).
\label{eq:sahe_objective}
\end{equation}
Here, \(\phi_d(I)\in[1,10]\) quantifies the quality of \(I\) along dimension \(d\). The constraint \(C_{\mathrm{str}}(I,U)=1\) requires the dependencies among \(T\), \(S\), \(M\), and \(R\) to form a coherent reasoning path aligned with the guiding principle encoded by \(U\). Further implementation details are provided in the supplementary material, Section D.

\paragraph{Initialization.}
Given a research question \(q\), SAHE first retrieves \(K\) highly relevant seed papers from HSRG. 
Each seed paper is represented as an HSRC chain and serves as a structured reasoning template. 
The LLM generates multiple candidate hypotheses from each seed, and candidates that violate basic structural consistency are filtered out. 
The remaining high-quality candidates form the initial population.

\paragraph{Dimension-aware evolutionary operators.}
Unlike traditional evolutionary methods that mutate hypotheses as unstructured text, SAHE applies operators to specific HSRC dimensions while maintaining cross-component consistency. 
\textbf{Target mutation} refines or expands the research objective using Target-level evidence from \(\mathcal{N}_{T}(q)\), while adjusting downstream components when necessary. 
\textbf{Strategy transplant} introduces alternative design principles from \(\mathcal{N}_{S}(q)\) and accepts them only when they remain compatible with the current target. 
\textbf{Method recombination} explores Method-level evidence from \(\mathcal{N}_{M}(q)\), allowing either full replacement or partial fusion of experimental procedures. 
\textbf{Material-specific inspiration} incorporates processing, characterization, or mechanism-level evidence from \(\mathcal{N}_{\mathrm{mat}}(q)\), while preserving the core material system.

\paragraph{Crossover and heuristic-guided fusion.}
SAHE further supports crossover between parent hypotheses \(I_a\) and \(I_b\). 
To avoid disrupting the reasoning structure, crossover is restricted to whole-dimension exchanges, such as \(S_a \leftrightarrow S_b\), followed by consistency repair over the remaining components. 
Beyond dimension-level exchange, SAHE leverages the heuristic component \(U\) as a high-level control signal. 
Rather than rewriting \(U\) independently, heuristic-guided fusion uses transferable design principles to regulate the joint evolution of \(T\), \(S\), \(M\), and \(R\). 
This encourages creative recombination while reducing the risk of generating hypotheses that are novel but disconnected from scientific reasoning constraints.

\paragraph{Evaluation and selection.}
In each generation, an LLM evaluates hypotheses according to the criteria in Eq.~\ref{eq:sahe_objective} and provides short refinement suggestions. 
We retain an elite subset of the highest-scoring candidates and apply semantic deduplication to preserve population diversity. 
After \(G\) evolution rounds, the final hypotheses are selected by an LLM-based final selection module from the highest-ranked non-duplicate candidates.

\section{Experiments}
\subsection{Experimental Setup}
We evaluate all methods on the hypothesis generation task using the temporally held-out test set of \textsc{HSRC-5000}. Given a research question \(q\), each method is required to generate hypotheses that are insightful, novel, significant, and scientifically well-designed. The 53 test problems are randomly sampled from papers published in or after 2025, and their research questions are manually constructed to expose the problem setting without revealing the reference solution. For generation, all LLM-based methods use the same backbone model, GPT-5.1, for fair comparison. The knowledge cutoff of GPT-5.1 is September 30, 2024, while all test-set papers are published in or after 2025, which helps reduce potential data leakage from model pretraining. For retrieval-based methods, the literature corpus, encoder, and retrieval budget \(K\) are fixed; for evolutionary methods, the population size, number of evolution rounds, and final selection budget are identical. Additional backbone robustness results using open-source backbones are reported in the supplementary material, Section G.

\paragraph{External baselines.}
We include three external baselines. 
\textbf{GraphRAG} is used as a knowledge-graph-based retrieval baseline, for which we use the publicly available implementation corresponding to the local-to-global graph retrieval framework of Edge et al.~\citep{edge2025localglobalgraphrag}. 
\textbf{DeepScientist} is an ICLR 2026 AI-scientist-style baseline~\citep{weng2026deepscientist}; since the full system targets end-to-end autonomous research, we use its hypothesis-generation component for a focused comparison. 
\textbf{MOOSE-Chem} is an ICLR 2025 chemistry-domain hypothesis generation method~\citep{yang2025moosechemlargelanguagemodels}.

\paragraph{Ablation variants.}
We further compare with four variants of our framework. 
\textbf{HSRG + one-shot} uses HSRG-retrieved evidence to generate hypotheses in a single pass without iterative evaluation or evolution. 
\textbf{HSRG + Eval (No SAHE)} performs iterative evaluation--refinement over HSRG-retrieved evidence: the model revises each hypothesis according to evaluator-identified weaknesses, but population-based mutation, crossover, and heuristic-guided fusion are removed. 
\textbf{RAG + SAHE} replaces HSRG retrieval with standard vector retrieval while keeping the same evolutionary procedure. 
\textbf{HSRG + SAHE, w/o U} removes heuristic-guided fusion from SAHE. 
\textbf{HSRG + SAHE} denotes the full method, combining HSRG-based structured retrieval, dimension-aware evolution, and heuristic-guided fusion.

A detailed description of the ablation settings is provided in the supplementary material, Section F.

Following prior work on hypothesis generation and creative idea evaluation, we use a four-dimensional evaluation protocol adapted to scientific hypothesis generation. Each hypothesis is scored from 1 to 10 on \textbf{Insightfulness}, \textbf{Novelty}, \textbf{Significance}, and \textbf{Design Quality}, and the overall score is computed as their average. To reduce evaluator-specific bias, we report results under three independent LLM judges and further conduct human re-evaluation. The human evaluation panel consists of one professor and two master's students, all with academic backgrounds related to materials science. Human scores are aggregated by evaluator expertise rather than a simple mean: the professor receives weight \(0.5\), and each master's student receives weight \(0.25\). All evaluators follow the same four-dimensional rubric; method identities are hidden and hypotheses are presented in randomized order.

\subsection{Main Results and Ablation Analysis}

\begin{figure}[t]
    \centering
    \includegraphics[width=0.78\columnwidth]{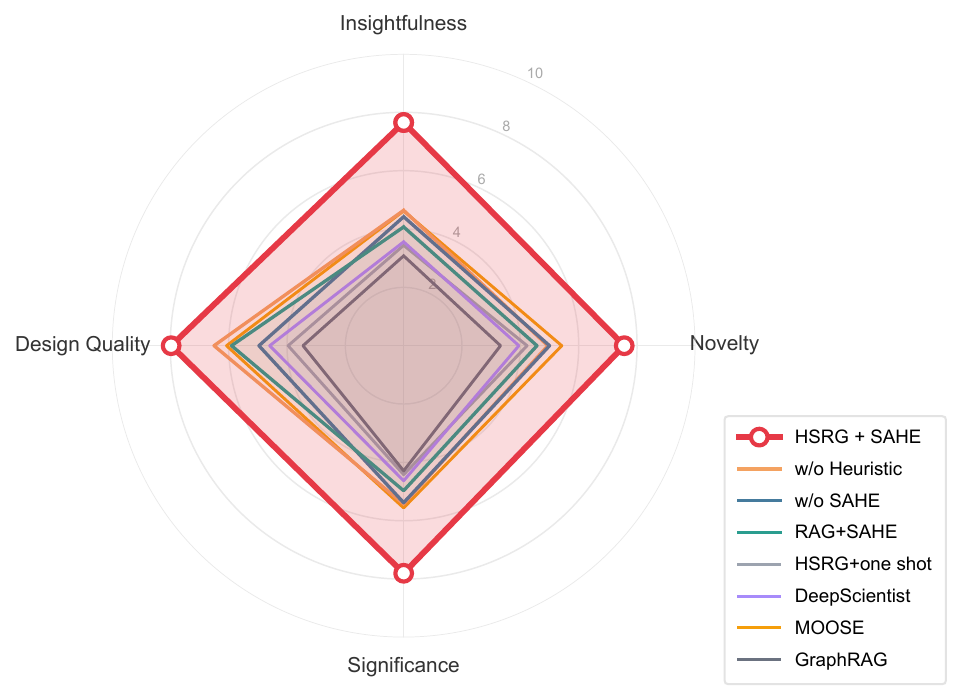}
    \caption{Judge-averaged multi-dimensional comparison across hypothesis generation methods. Scores use a 1--10 rubric, where higher is better, and Overall is the average of Insightfulness, Novelty, Significance, and Design Quality.}
    \label{fig:radar_comparison}
\end{figure}

Table~\ref{tab:multi_evaluator_results} reports the main results on the temporally held-out HSRC-5000 test set under three LLM judges and human evaluation. Figure~\ref{fig:radar_comparison} visualizes the multi-dimensional comparison. Although different evaluators exhibit different score calibrations, the overall trend is consistent: \textbf{HSRG + SAHE} achieves the highest Overall score under Gemini, DeepSeek, Claude, and human evaluation.

\begin{figure}[t]
    \centering
    \includegraphics[width=0.78\columnwidth]{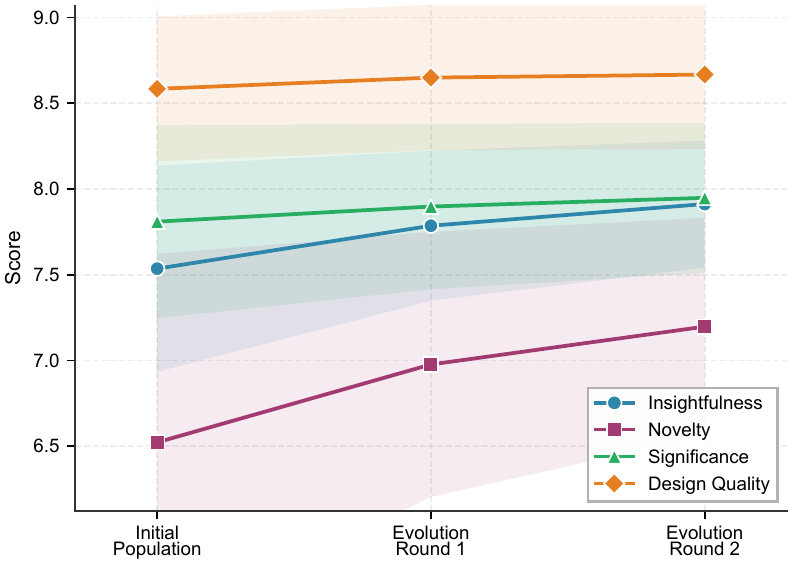}
    \caption{Evolution of population-level evaluation scores across generations under the 1--10 evaluation rubric.}
    \label{fig:score_dynamics}
\end{figure}

\begin{figure}[t]
    \centering
    \includegraphics[width=0.72\columnwidth]{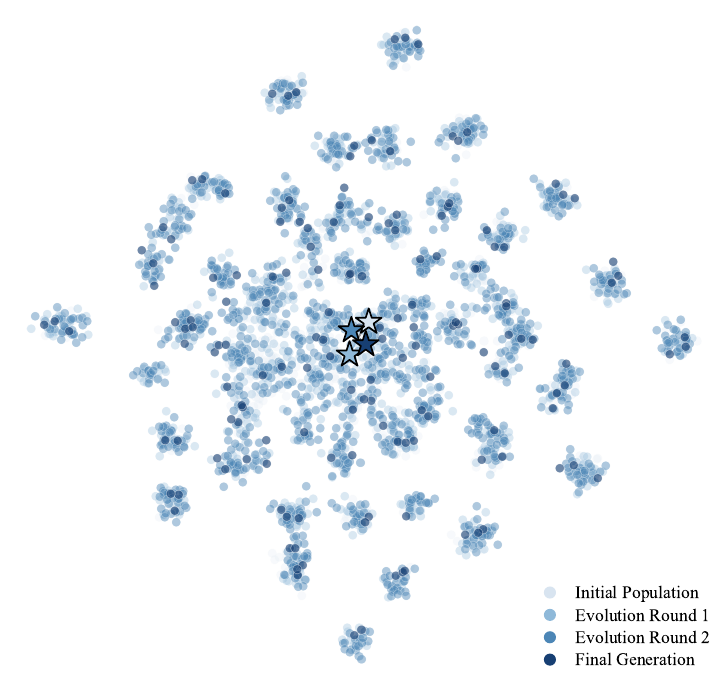}
    \caption{t-SNE projection of generated hypotheses in semantic embedding space, with stars indicating generation centroids.}
    \label{fig:semantic_trajectory}
\end{figure}

\begin{table*}[!t]
\centering
\footnotesize
\setlength{\tabcolsep}{1.8pt}
\newcommand{\avgcell}[1]{#1}
\begin{tabular}{@{}l@{\hspace{2pt}}*{5}{c}@{\hspace{6pt}}*{5}{c}@{\hspace{6pt}}*{5}{c}@{\hspace{6pt}}*{5}{c}@{}}
\toprule
\textbf{Method} &
\multicolumn{5}{c}{\textbf{Gemini}} &
\multicolumn{5}{c}{\textbf{DeepSeek}} &
\multicolumn{5}{c}{\textbf{Claude}} &
\multicolumn{5}{c}{\textbf{Human}} \\
\cmidrule(lr){2-6}\cmidrule(lr){7-11}\cmidrule(lr){12-16}\cmidrule(l){17-21}
& Ins. & Nov. & Sig. & Des. & \avgcell{Avg.}
& Ins. & Nov. & Sig. & Des. & \avgcell{Avg.}
& Ins. & Nov. & Sig. & Des. & \avgcell{Avg.}
& Ins. & Nov. & Sig. & Des. & \avgcell{Avg.} \\
\midrule
GraphRAG
& 3.08 & 3.32 & 4.29 & 3.45 & \avgcell{3.53}
& 3.82 & 3.83 & 5.65 & 5.18 & \avgcell{4.62}
& 3.70 & 4.07 & 4.85 & 5.77 & \avgcell{4.60}
& 4.49 & 4.13 & 5.68 & 5.52 & \avgcell{4.96} \\
DeepScientist (ICLR26)
& 3.56 & 3.95 & 4.63 & 4.59 & \avgcell{4.18}
& 4.31 & 4.26 & 5.85 & 6.28 & \avgcell{5.17}
& 4.06 & 4.43 & 5.03 & 6.13 & \avgcell{4.91}
& 4.97 & 4.82 & 6.04 & 6.63 & \avgcell{5.62} \\
MOOSE-Chem (ICLR25)
& \textit{4.62} & \underline{5.42} & \underline{5.56} & \textit{6.07} & \avgcell{\underline{5.42}}
& 4.83 & 4.89 & 6.13 & 5.10 & \avgcell{5.24}
& \textit{4.52} & \underline{4.95} & 4.98 & \underline{6.73} & \avgcell{\textit{5.29}}
& 6.03 & \underline{6.10} & 6.73 & 7.76 & \avgcell{\textit{6.66}} \\
HSRG + one-shot
& 3.44 & 4.23 & 4.42 & 3.96 & \avgcell{4.01}
& 4.54 & 4.46 & 6.06 & 6.21 & \avgcell{5.32}
& 4.10 & 4.53 & 5.03 & 5.95 & \avgcell{4.90}
& 4.99 & 4.96 & 5.99 & 6.01 & \avgcell{5.49} \\
HSRG + Eval (No SAHE)
& 4.42 & \textit{5.00} & 5.38 & 4.96 & \avgcell{4.94}
& 5.08 & 4.96 & 6.59 & 7.14 & \avgcell{5.94}
& 3.67 & 3.31 & 4.51 & 5.74 & \avgcell{4.31}
& \textit{6.10} & 5.91 & \underline{7.20} & 7.37 & \avgcell{6.64} \\
RAG + SAHE
& 4.07 & 4.57 & 4.97 & 5.90 & \avgcell{4.88}
& \textit{5.40} & \underline{5.14} & \underline{6.81} & \underline{7.78} & \avgcell{\underline{6.28}}
& 4.36 & 4.66 & \textit{5.28} & 6.60 & \avgcell{5.22}
& 5.91 & 5.77 & 6.87 & \underline{7.82} & \avgcell{6.59} \\
HSRG + SAHE, w/o U
& \underline{4.64} & 4.94 & \textit{5.43} & \underline{6.50} & \avgcell{\textit{5.38}}
& \underline{5.45} & \textit{5.09} & \textit{6.69} & \textit{7.71} & \avgcell{\textit{6.24}}
& \underline{4.65} & \textit{4.86} & \underline{5.37} & \textbf{6.78} & \avgcell{\underline{5.42}}
& \underline{6.18} & \textit{5.96} & \textit{7.02} & \textit{7.78} & \avgcell{\underline{6.74}} \\
HSRG + SAHE
& \textbf{7.65} & \textbf{7.56} & \textbf{7.80} & \textbf{7.97} & \avgcell{\textbf{7.74}}
& \textbf{7.25} & \textbf{6.59} & \textbf{8.00} & \textbf{8.36} & \avgcell{\textbf{7.55}}
& \textbf{7.09} & \textbf{6.90} & \textbf{6.38} & \textit{6.65} & \avgcell{\textbf{6.75}}
& \textbf{6.41} & \textbf{6.21} & \textbf{7.28} & \textbf{8.25} & \avgcell{\textbf{7.03}} \\
\bottomrule
\end{tabular}
\caption{Performance comparison of hypothesis generation methods on the HSRC-5000 test set under multiple LLM judges and human evaluation (maximum score: 10; Ins./Nov./Sig./Des./Avg. denote Insightfulness, Novelty, Significance, Design Quality, and Overall, respectively). Best results are bolded, second-best results are underlined, and third-best results are italicized.}
\label{tab:multi_evaluator_results}
\end{table*}

\paragraph{Robust gains across evaluators.}
The full model shows a large margin over external baselines under all LLM judges. Compared with the strongest external baseline, MOOSE-Chem, \textbf{HSRG + SAHE} improves Overall score by 2.32 points under Gemini, 2.31 points under DeepSeek, and 1.46 points under Claude. Human evaluation shows a smaller but still consistent advantage: the full model achieves an Overall score of 7.03, outperforming MOOSE-Chem (6.66), HSRG + Eval (6.64), and RAG + SAHE (6.59). This gap is important because human scores are less separated than LLM-judge scores, yet the ranking still favors the full method.

\paragraph{Structured retrieval, rather than retrieval alone, drives the gain.}
GraphRAG is weakest or near-weakest across evaluators, indicating that a generic graph organization does not expose the reasoning roles needed for this task. More directly, \textbf{RAG + SAHE} preserves the full evolutionary controller but replaces HSRG with paper-level vector retrieval; it remains well below the full model under Gemini (4.88 vs. 7.74 Overall) and Claude (5.22 vs. 6.75). Its relatively strong Design Quality but weaker Insightfulness and Novelty suggest that undifferentiated literature can support plausible designs, whereas dimension-aligned HSRG evidence is needed to reorganize knowledge into less obvious hypothesis directions. Detailed case studies of mechanism-level reasoning are provided in the supplementary material, Section J.

\paragraph{Evaluation-only refinement is insufficient.}
\textbf{HSRG + Eval (No SAHE)} uses the same structured evidence but removes population-based mutation, crossover, and heuristic-guided fusion. Its human Overall score is competitive (6.64), but it remains lower than the full model (7.03). This suggests that iterative evaluation can polish or locally repair hypotheses, but it does not provide the same global exploration ability as evolutionary search. In particular, evaluation-only refinement tends to improve the surface coherence of a candidate, whereas SAHE explores alternative targets, strategies, methods, and material-specific inspirations across the structured search space.

\paragraph{Heuristic guidance improves high-level scientific alignment.}
Removing heuristic-guided fusion leads to a consistent drop in Overall score relative to the full model across all evaluators. The gap is especially large under Gemini (5.38 vs. 7.74) and DeepSeek (6.24 vs. 7.55). Human evaluation also favors the full model in Overall score (7.03 vs. 6.74). Notably, \textbf{HSRG + SAHE, w/o U} remains strong in Design Quality, and even slightly exceeds the full model under Claude on this dimension. This indicates that the core Target--Strategy--Method--Result chain is sufficient to produce feasible and well-formed designs, while heuristic guidance mainly contributes to higher-level abstraction, scientific insight, and alignment with transferable materials-design principles.

\paragraph{Comparison with AI-scientist and chemistry-domain baselines.}
DeepScientist and MOOSE-Chem provide two different external reference points. DeepScientist represents an AI-scientist-style hypothesis generation pipeline, but its hypothesis-generation component alone does not match the performance of structure-aware evolution. MOOSE-Chem is stronger, especially under Gemini and human evaluation, reflecting the relevance of chemistry-domain hypothesis generation to materials science. However, both baselines operate primarily over holistic textual proposals, whereas SAHE explicitly decomposes hypotheses into reasoning dimensions and evolves them under structural constraints. The consistent advantage of HSRG + SAHE suggests that the main benefit comes not simply from using a stronger generator, but from making the hypothesis search space explicitly structured.

\paragraph{Summary.}
Overall, the results support three conclusions. First, materials-science hypothesis generation benefits from representing hypotheses as structured reasoning chains rather than free-form text. Second, retrieval is most effective when it is aligned with hypothesis components, as shown by the gap between HSRG-based retrieval and both RAG + SAHE and GraphRAG. Third, the best performance arises from the combination of structured retrieval, dimension-aware evolutionary search, and heuristic-guided fusion. This combination improves both LLM-judge scores and human evaluation, providing stronger evidence that SAHE generates hypotheses that are both creative and scientifically grounded.

\subsection{Fine-Grained Operator Ablation}

We further examine the contribution of individual SAHE operators. Table~\ref{tab:main_operator_summary} reports three selection-relevant statistics: the improvement rate, the average gain among improving children \(\Delta^+\), and the best one-step gain.

\begin{table}[t]
\centering
\small
\setlength{\tabcolsep}{4pt}
\begin{tabular}{lrrr}
\toprule
Operator & Impr.(\%) & Mean \(\Delta^+\) & Best \(\Delta\) \\
\midrule
Target mutation & 23.1 & +0.199 & +0.550 \\
Strategy transplant & 21.8 & \textbf{+0.345} & +1.450 \\
Method recombination & 18.5 & +0.341 & +1.075 \\
Material-specific inspiration & 17.7 & +0.338 & +1.225 \\
Crossover & \textbf{38.8} & +0.328 & +1.425 \\
Heuristic-guided fusion & 29.5 & +0.331 & \textbf{+1.750} \\
\bottomrule
\end{tabular}
\caption{Operator-level summary for SAHE.}
\label{tab:main_operator_summary}
\end{table}

The results show complementary functions among the operators. Dimension-aware operators introduce useful positive-tail candidates from different HSRC dimensions, with Strategy transplant and Method recombination producing the strongest conditional gains. Crossover is the most reliable operator, consistent with its restriction to whole-dimension exchanges between competitive parents. Heuristic-guided fusion has the largest best gain, supporting \(U\) as a high-level signal for coordinating \(T,S,M,R\). Detailed operator tables, lineage analyses, and qualitative controllability cases are provided in the supplementary material, Sections H and I.

\subsection{Evolutionary Dynamics Analysis}

Beyond endpoint performance, we analyze how SAHE improves hypotheses during evolution. 
Figure~\ref{fig:score_dynamics} shows that the population-level evaluation scores generally increase from the initial population to later generations. 
Design Quality and Significance start from relatively high values and remain stable, suggesting that seed-paper initialization already provides plausible experimental designs. 
In contrast, Novelty shows the largest relative improvement, indicating that dimension-wise mutation, crossover, and heuristic-guided fusion mainly expand the search toward less obvious hypothesis directions rather than merely polishing initial candidates. 
This pattern supports our view that SAHE acts as a structured search procedure over reasoning components, not simply as iterative prompt refinement.

Figure~\ref{fig:semantic_trajectory} provides a qualitative view of the population trajectory in semantic space. 
For this visualization, we encode generated hypotheses from all generations using the same MatSciBERT semantic encoder used for reasoning-chain alignment, apply t-SNE jointly to the resulting embeddings, and compute each generation centroid in the projected two-dimensional space. 
The generation centroids move progressively, suggesting that evolution shifts the population toward new regions of the hypothesis space. 
Meanwhile, final-generation hypotheses remain distributed rather than collapsing into a single cluster, indicating that semantic deduplication and population-based selection help preserve diversity while improving quality. 
Together with the multi-dimensional comparison in Figure~\ref{fig:radar_comparison}, these dynamics suggest that the gains of HSRG + SAHE come from balancing exploitation of high-scoring reasoning patterns with exploration of alternative Target--Strategy--Method--Result combinations.

Overall, the dynamics analysis complements the endpoint results in Table~\ref{tab:multi_evaluator_results}: SAHE does not simply select better initial samples, but progressively improves the population while maintaining semantic diversity. This supports the use of structured evolutionary search as a mechanism for controllable hypothesis generation.

\section{Conclusion}

We formulate scientific hypothesis generation as structured search over explicit reasoning components rather than unconstrained text generation. To support this formulation, we introduce \textsc{HSRC-5000}, construct HSRG for structure-aware retrieval, and propose SAHE for dimension-aware evolutionary hypothesis generation. Experiments on the HSRC-5000 test set show that HSRG + SAHE consistently outperforms retrieval-based, graph-retrieval, evaluation-only, chemistry-domain, and AI-scientist baselines across multiple LLM judges and human evaluation. These results show that the proposed HSRC--HSRG--SAHE framework provides a practical approach to controllable, interpretable, and higher-quality hypothesis generation.

\bibliography{custom}

\clearpage
\appendix

\section{Limitations}

HSRC-5000 is currently built from materials-science literature, and extending the framework to broader scientific domains remains future work. SAHE also relies on LLM-based generation and evaluation, so generated hypotheses should be regarded as candidate directions that require downstream experimental validation.
\section{Case Analysis of Text-Level Hypothesis Generation: MOOSE-Chem}
\label{app:text_level_case_analysis}

This appendix provides a code-grounded analysis of \textsc{MOOSE-Chem} as a representative text-level scientific hypothesis generation baseline. We focus on \textsc{MOOSE-Chem} because it is the strongest domain-specific baseline in our chemistry setting, and because its released implementation makes the design choices of a modern LLM hypothesis-generation system unusually explicit. Our analysis below is based on the released pipeline rather than only on the high-level description in the paper.

\subsection{Why \textsc{MOOSE-Chem} is a Strong and Relevant Text-Level Baseline}

\textsc{MOOSE-Chem} is not a weak strawman. On the contrary, it is a carefully engineered multi-stage system that already includes several mechanisms that many simpler LLM baselines omit: multi-round inspiration retrieval, prompt-conditioned mutation, iterative self-refinement, cross-inspiration recombination, and LLM-based ranking. The core question for our paper is therefore not whether text-level generation can work at all. It clearly can. The more precise question is what kind of reasoning state such a system maintains internally, and what limitations follow from operating almost entirely on natural-language objects.

The key observation is that \textsc{MOOSE-Chem} represents nearly every intermediate object as text:
\begin{itemize}
    \item the research problem is represented as a textual research question plus a textual background survey;
    \item the retrieval corpus is represented as title--abstract pairs;
    \item inspirations are selected via natural-language rationales;
    \item candidate methods are represented as free-form hypotheses and free-form ``reasoning process'' paragraphs;
    \item refinement is performed through free-form textual critique;
    \item search control is driven by LLM-generated scalar scores with textual reasons.
\end{itemize}
There is no explicit symbolic or typed representation of scientific structure such as target, strategy, mechanism, method, or expected result. The system therefore performs a sophisticated search over text, but the reasoning structure itself remains implicit inside the language model.

\begin{table*}[t]
\centering
\small
\setlength{\tabcolsep}{5pt}
\begin{tabularx}{\textwidth}{p{0.17\textwidth}p{0.24\textwidth}p{0.17\textwidth}X}
\toprule
\textbf{Pipeline stage} & \textbf{Primary textual inputs} & \textbf{Primary textual outputs} & \textbf{What this means structurally} \\
\midrule
Inspiration retrieval & research question, background survey, title--abstract candidates & selected titles and free-form reasons & Retrieval is framed as generative judgment over abstracts rather than explicit evidence decomposition. \\

Single-inspiration composition & research question, survey, one inspiration title/abstract/reason & reasoning paragraph plus free-form hypothesis & The mapping from inspiration to proposed method is latent inside the prompt response. \\

Mutation within an inspiration island & current inspiration plus previous hypotheses & new hypothesis that should be ``different'' in its main method & Diversity is enforced textually; distinctness is not checked against an explicit mechanism graph. \\

Iterative refinement & current hypothesis plus textual four-aspect feedback & rewritten hypothesis & Critique and repair occur in natural language, so edits may improve surface detail while drifting in mechanism. \\

Cross-inspiration recombination & core inspiration, current hypothesis, complementary inspiration, complementary hypothesis & merged hypothesis & Recombination operates over text summaries of ideas, not over explicit compositional scientific primitives. \\

Ranking and branch selection & final hypothesis text & four aspect scores plus reasons & Search control is based on LLM self-evaluation rather than a decoupled verifier. \\
\bottomrule
\end{tabularx}
\caption{As implemented, \textsc{MOOSE-Chem} performs a strong multi-stage search, but every major state transition is mediated through natural-language representations. This is why we refer to it as a text-level hypothesis generation pipeline.}
\label{tab:moose_text_level_summary}
\end{table*}

\subsection{End-to-End Pipeline Dissection}

\paragraph{Inputs and default operating regime.}
The released repository states that the system can be driven by only three inputs: a research question, a short background survey, and an inspiration corpus of title--abstract pairs. In the default \texttt{main.sh}, inspiration retrieval, hypothesis composition, and ranking are executed as three separate stages. The default configuration is already informative about the intended search behavior:
\begin{itemize}
    \item retrieval uses \texttt{num\_screening\_window\_size=15}, \texttt{num\_screening\_keep\_size=3}, and \texttt{num\_round\_of\_screening=4};
    \item composition uses \texttt{num\_mutations=3}, \texttt{num\_itr\_self\_refine=3}, \texttt{if\_mutate\_inside\_same\_bkg\_insp=1}, \texttt{if\_mutate\_between\_diff\_insp=1}, and \texttt{max\_inspiration\_search\_steps=3};
    \item the optional self-exploration branch exists in code, but the released default script sets \texttt{if\_self\_explore=0}, so the practical default is retrieval plus mutation plus recombination plus LLM ranking.
\end{itemize}

\paragraph{Stage 1: multi-round inspiration retrieval from title--abstract text.}
The retrieval stage in \texttt{inspiration\_screening.py} does not embed or cluster papers into an explicit scientific concept space. Instead, it presents windows of candidate title--abstract pairs to the LLM and asks which papers could serve as inspirations for the research question. In the default mode (\texttt{if\_select\_based\_on\_similarity=0}), the model is not asked for pure semantic similarity. It is asked to select papers that could \emph{help form a novel, valid, and significant hypothesis}. This is already a strong design choice: retrieval is conditioned not only on topical relevance, but also on an imagined downstream generative utility.

The process is essentially tournament-style elimination over textual abstracts. In each window, the model selects three candidates and provides reasons. The retained candidates are then screened again in the next round. As a result, the system gradually compresses a large corpus of abstract-level textual descriptions into a small set of ``inspirations'' that are themselves still represented only by title, abstract, and a free-form rationale.

This stage is effective as a lightweight search heuristic, but it also reveals the text-level nature of the pipeline. The model is not asked to extract a structured scientific mechanism from each paper. It is asked to judge, from title and abstract alone, whether a paper might be inspirational for a later text-generation step.

\paragraph{Stage 2: single-inspiration hypothesis composition.}
After retrieval, hypothesis composition begins from a selected round of inspirations. Importantly, the released default composition step loads \path{idx_round_of_first_step_insp_screening=2}, i.e., the third screening round rather than necessarily the final retrieval round. This suggests that the implemented system intentionally preserves a small candidate set instead of collapsing too aggressively to a single paper.

For each inspiration, \texttt{hypothesis\_generation.py} creates an ``inspiration island.'' The initial prompt sees:
\begin{itemize}
    \item the research question;
    \item the background survey;
    \item one inspiration title and abstract;
    \item one free-form reason why that inspiration may help.
\end{itemize}
The LLM then produces a \texttt{Reasoning Process} paragraph and a \texttt{Hypothesis}. This is the canonical \textsc{MOOSE-Chem} move: given a textual description of prior work and a textual description of an inspiration paper, the model writes a new textual proposal that is intended to be novel, valid, significant, and detailed.

\paragraph{Stage 3: mutation within the same inspiration island.}
The first generated hypothesis is not the end of the search. The system then generates additional mutation lines. These prompts explicitly instruct the model to create a new hypothesis whose ``main method'' is distinct from previous ones, while still remaining meaningfully connected to the same research question and inspiration. This is a nontrivial strength of the baseline: it is not satisfied with one completion, but actively searches for alternative uses of the same inspiration.

However, the notion of distinctness is itself textual. The model is told not to merely add a new concept for superficial difference, but to differ in methodology. Yet methodology is not represented in a typed form. The model must infer what counts as a new method from previously written hypotheses. In other words, diversity is enforced through prompt instructions over text, not through explicit state constraints.

\paragraph{Stage 4: iterative textual self-refinement.}
Each mutation line is refined for several iterations (\texttt{num\_itr\_self\_refine=3} in the default script). At each iteration, the current hypothesis receives textual feedback and is then rewritten. The feedback prompt asks the model to critique four aspects:
\begin{itemize}
    \item specificity,
    \item novelty,
    \item validity/effectiveness,
    \item significance.
\end{itemize}
The subsequent rewrite prompt explicitly tells the model to improve the method itself rather than merely add claims about expected performance or impact.

This refinement loop is one reason why \textsc{MOOSE-Chem} is a serious baseline: it operationalizes self-critique rather than using a single-pass generation baseline. But the same design also creates an important methodological coupling. The generator, critic, and rewriter all speak the same natural-language interface and are often backed by the same model family. As a result, the system may become highly fluent at rewriting toward what the evaluator prompt prefers, without ever externalizing whether the underlying scientific mechanism has truly improved.

\paragraph{Stage 5: intra-island and cross-island recombination.}
Once several mutation lines exist for the same inspiration, \textsc{MOOSE-Chem} performs an intra-island recombination step. The model sees multiple hypotheses generated from the same inspiration and is asked to combine their ``bright parts'' into a better one. This is again an intuitively strong heuristic, but the combination target is still free-form text.

The more distinctive operation is cross-inspiration recombination. Here the system first ranks candidate hypothesis nodes by their self-evaluated average score. It then screens additional inspirations that may complement the current core inspiration. Crucially, this complementary screening is not done only over other papers. It is done over \emph{other papers together with the hypotheses already generated from those papers}. The recombination prompt therefore receives:
\begin{itemize}
    \item a core inspiration;
    \item a current hypothesis derived from that core inspiration;
    \item a complementary inspiration;
    \item a hypothesis already derived from the complementary inspiration.
\end{itemize}
The model is then asked to synthesize a better hypothesis by borrowing the bright parts of both.

This is a strong search heuristic, but it is also a clear example of the system staying at the text level. The recombination object is not a structured merge of mechanisms; it is a merge of textual descriptions of mechanisms, each already partially shaped by earlier prompts.

\paragraph{Stage 6: ranking and search control through self-evaluation.}
The final hypothesis of each line receives numerical LLM scores in four dimensions: validness, novelty, significance, and specificity. These scores are averaged and used in two places:
\begin{itemize}
    \item to rank final hypotheses in \texttt{evaluate.py};
    \item to decide which nodes are worth expanding during later recombination steps in \path{select_top_self_evaluated_hypothesis()}.
\end{itemize}
This means that search control is endogenous to the same text-level evaluator. Branch expansion is determined by what the LLM believes sounds more valid, novel, significant, and specific, rather than by an external scientific verifier or a structured mechanism-level consistency check.

There is also a benchmark-only ``matched score'' module that compares a generated hypothesis to a ground-truth hypothesis and manually curated key points. Importantly, this is an analysis module rather than the main deployment-time controller. It is not what drives generation in the default released pipeline; it is used to study rediscovery quality after the fact.

\subsection{Prompt Taxonomy and What the Prompts Actually Encourage}

The repository's prompt library is unusually revealing. It shows that much of \textsc{MOOSE-Chem}'s behavior comes not from an explicit scientific formalism, but from a layered prompt stack that assigns the LLM different roles at different moments.

\begin{table*}[t]
\centering
\footnotesize
\setlength{\tabcolsep}{2pt}
\begin{tabular}{>{\raggedright\arraybackslash}p{0.28\textwidth}>{\raggedright\arraybackslash}p{0.16\textwidth}>{\raggedright\arraybackslash}p{0.18\textwidth}>{\raggedright\arraybackslash}p{0.30\textwidth}}
\toprule
\textbf{Prompt family} & \textbf{Main inputs} & \textbf{Requested output} & \textbf{Behavioral consequence} \\
\midrule
\path{first_round_inspiration_screening} & question, survey, title--abstract candidates & selected titles with reasons & Retrieves by hypothesized downstream usefulness, not only topical similarity. \\

\path{coarse_hypothesis_generation_only_core_inspiration} & question, survey, one inspiration title/abstract/reason & reasoning process plus hypothesis & Converts one inspiration into a free-form methodological proposal. \\

\path{hypothesis_generation_mutation_different_with_prev_mutations_only_core_inspiration} & same as above plus prior hypotheses & a distinct hypothesis & Encourages diversity, but ``distinctness'' is judged over text rather than explicit mechanism fields. \\

\path{four_aspects_checking_and_hypothesis_generation_with_feedback_only_core_inspiration} & current hypothesis and textual critique & free-form feedback, then rewritten hypothesis & Couples generation to a self-critique loop that improves alignment with the evaluator prompt. \\

\path{additional_round_inspiration_screening} & current core inspiration, current hypothesis, candidate inspiration--hypothesis pairs & complementary titles with reasons & Selects complements based on textual compatibility of already-generated hypotheses. \\

\path{final_recombinational_mutation_hyp_gene_between_diff_inspiration} & core inspiration, current hypothesis, complementary inspiration, complementary hypothesis & recombined hypothesis & Merges textual proposals rather than explicit scientific substructures. \\

\path{four_aspects_self_numerical_evaluation} & final hypothesis text & 1--5 scores with reasons & Uses LLM self-evaluation to rank and prune the search tree. \\

\path{eval_matched_score} & generated hypothesis, ground truth hypothesis, key-point summary & matched score plus reason & Useful for rediscovery analysis, but not the main controller during generation. \\
\bottomrule
\end{tabular}
\caption{Prompt families that define the effective behavior of \textsc{MOOSE-Chem}. The key point is not simply that prompts exist, but that they collectively implement retrieval, generation, criticism, recombination, and ranking as text-to-text or text-to-score transformations.}
\label{tab:moose_prompt_taxonomy}
\end{table*}

\paragraph{Prompt-level observation 1: the system is heavily aspiration-shaped.}
Many prompts explicitly frame the task as generating a hypothesis suitable for \emph{Nature} or \emph{Science}. This is not a cosmetic detail. It introduces a strong prior toward novelty, significance, and broad impact at every stage, including retrieval, mutation, and refinement. Such framing can improve ambition, but it can also bias the system toward over-claiming, over-combination, or preferring hypotheses that sound ``important'' in text even when the mechanistic basis is still fragile.

\paragraph{Prompt-level observation 2: the system values actionable detail, but may incentivize fabricated detail.}
The global hypothesis-generation guide explicitly asks for detailed, mechanistic, method-centric hypotheses and encourages the model to provide parameters, conditions, and operational procedures when possible. This is one of the strongest parts of the design, because it pushes outputs beyond vague brainstorming. At the same time, when a model is asked to be highly specific in the absence of structured evidential grounding, it may respond by inventing concrete but weakly justified details.

This tendency is already visible in the repository's own qualitative example in the README: the rediscovered electrocatalytic deuteration hypothesis preserves meaningful anchors such as ruthenium and \textit{D}\textsubscript{2}\textit{O}, but also adds highly specific reactor components, doping ratios, membrane thicknesses, and voltammetry settings that are not the central scientific contribution of the ground truth. That example is informative because it shows both the strength and the risk of prompt-driven detail: the system can generate impressively concrete text, but the extra detail is not necessarily equivalent to better scientific structure.

\paragraph{Prompt-level observation 3: complementarity is judged after hypotheses are already written.}
The additional-round screening prompt does not ask, ``Which paper contributes a complementary mechanism?'' in an explicit, structured sense. Instead, it presents candidate papers together with the hypotheses already generated from them, and asks which candidates best complement the current hypothesis. This is efficient, but it also creates a self-reinforcing loop: later search decisions are conditioned on earlier generations, not only on the source evidence itself.

\paragraph{Prompt-level observation 4: evaluator and generator objectives are entangled.}
The same four dimensions that guide refinement also guide numerical ranking. As a result, the search is naturally pulled toward hypotheses that satisfy the evaluator prompt's preferences. This is not necessarily wrong, but it means that the optimization target is prompt-induced and internal to the language model, rather than externally grounded in explicit scientific constraints or independently verified mechanistic representations.

\subsection{Why This Is Still a Text-Level Reasoning Pipeline}

The easiest way to misunderstand \textsc{MOOSE-Chem} is to equate multiple stages with explicit structure. It certainly has multiple stages. What it lacks is an explicit scientific state representation that persists across those stages.

\paragraph{All persistent states are textual.}
The system stores question text, survey text, inspiration title/abstract text, hypothesis text, feedback text, and score text. It does not store a typed hypothesis schema such as \emph{problem target}, \emph{core strategy}, \emph{mechanistic lever}, \emph{experimental intervention}, and \emph{expected outcome}. Consequently, any such decomposition must be inferred repeatedly by the LLM from free-form natural language.

\paragraph{Mechanism preservation is implicit rather than checked.}
When a mutation or recombination step is produced, there is no explicit verifier that checks whether the original inspiration's key scientific role has been preserved, weakened, replaced, or contradicted. A new hypothesis may remain highly related at the topic level while drifting substantially in its actual mechanism. The code includes ground-truth matched-score analysis for benchmarking, but that is an offline diagnostic, not the main internal constraint during generation.

\paragraph{Search control depends on self-judgment.}
Expansion decisions depend on the model's own scores for validity, novelty, significance, and specificity. This makes the system coherent as an autonomous text-search pipeline, but it also means that generation and evaluation are only partially decoupled. When the same model family both proposes and judges hypotheses, the search may converge toward what the evaluator prompt rewards linguistically, not necessarily toward what is most mechanistically faithful or experimentally grounded.

\subsection{What \textsc{MOOSE-Chem} Gets Right}

To be fair, several parts of \textsc{MOOSE-Chem} are strong and worth preserving.

\paragraph{It treats hypothesis discovery as search rather than single-shot completion.}
The pipeline explicitly acknowledges that good scientific ideas are unlikely to emerge from one prompt call. Multi-round retrieval, mutation, refinement, and recombination are all reasonable approximations of exploratory scientific ideation.

\paragraph{It injects domain priors into prompts instead of using generic brainstorming prompts.}
The chemistry-specific framing, the emphasis on mechanistic detail, and the insistence on novelty and feasibility make it substantially stronger than a generic ``propose a new idea'' baseline.

\paragraph{It uses textual feedback as an optimization signal.}
The feedback loops do improve outputs relative to single-pass generation. In practice, this makes the baseline more competitive, not less.

\paragraph{It recognizes that multiple inspirations may be needed.}
The cross-inspiration design is a particularly important insight. Many high-impact scientific hypotheses are indeed compositional. \textsc{MOOSE-Chem} captures this intuition, even if the composition is implemented through text rather than explicit mechanism graphs.

\subsection{Where the Prompted Text-Level Design Becomes Limiting}

The limitations that motivate our method are therefore not superficial complaints; they arise from the representation choice itself.

\paragraph{Limitation 1: abstraction and mechanism are conflated in one text channel.}
The same paragraph often has to carry problem framing, mechanistic novelty, methodological steps, operational details, and anticipated impact. This makes it hard to tell whether a new candidate preserved the right scientific core or merely produced a plausible-looking alternative.

\paragraph{Limitation 2: refinement may improve fluency while weakening scientific identity.}
Because hypotheses are repeatedly rewritten from feedback, later versions can become more polished and more specific, yet also less faithful to the original mechanism that made the inspiration scientifically relevant. In a structured system, one would ideally preserve some fields while editing others. In a free-form system, everything is editable at once.

\paragraph{Limitation 3: highly specific details can become a substitute for actual grounding.}
The prompt stack encourages concrete settings, parameters, and procedural details. This is often useful, but it can also make outputs appear more rigorous than they really are. Parameter richness is not the same as mechanism correctness.

\paragraph{Limitation 4: evaluation is mostly internal to the language model.}
When ranking, branch selection, and critique all rely on LLM judgments over text, the system becomes vulnerable to self-consistency bias. A hypothesis that fits the evaluator's internal preferences may be repeatedly promoted even if its core mechanism is only loosely supported by the source inspirations.

\subsection{Implications for Our Structured Approach}

Our goal is therefore not to dismiss text-level systems such as \textsc{MOOSE-Chem}. In fact, the baseline is strong precisely because it captures several correct intuitions: hypothesis generation should be multi-stage, inspiration-aware, iterative, and critic-guided. What our method changes is the level at which these operations are carried out.

In our framework, the key scientific components of a hypothesis are externalized rather than left implicit inside a free-form paragraph. This matters for three reasons. First, it makes it easier to preserve the scientific identity of a candidate through mutation and refinement. Second, it makes comparison to ground truth or to alternative candidates more discriminative, because we can distinguish overlap in target, strategy, method, and expected result instead of only comparing broad topical similarity. Third, it reduces the chance that textual fluency or over-specified surface detail is mistaken for genuine mechanistic alignment.

In short, \textsc{MOOSE-Chem} is a strong representative of what text-level LLM hypothesis generation can already achieve. Its success validates the importance of retrieval, iterative search, and LLM self-critique. Its limitations motivate why explicitly modeling scientific reasoning structure is the next necessary step.

\section{Dataset Details}
\label{sec:dataset_details}

\subsection{Data Collection and Filtering}

We construct HSRC-5000 from the materials science domain, targeting high-quality research articles published in peer-reviewed journals. The data collection pipeline proceeds as follows. First, we query major academic databases, including Web of Science and Crossref, for materials science articles with complete metadata. Second, we retain papers published in Q1 or Q2 journals according to the Journal Citation Reports (JCR) partition system, ensuring both domain coverage and source credibility. Third, we filter papers that contain sufficient experimental or methodological detail for structured reasoning-chain extraction. After filtering, the final dataset contains 5,460 high-quality papers from 480 journals, spanning 1991--2026.

\subsection{Temporal Split}

To evaluate the model's ability to generate hypotheses for emerging materials-science problems, we partition the dataset strictly along the temporal axis:
\begin{itemize}
    \item \textbf{Retrieval Corpus}: 5,407 papers published before 2025, used as the knowledge base for retrieval and reasoning-pattern learning.
    \item \textbf{Test Set}: 53 papers randomly sampled from papers published in 2025 or later, each accompanied by a manually constructed research question, used to evaluate hypothesis generation for recently emerging materials-science problems.
\end{itemize}

This time-aware split reduces the risk of information leakage and provides a realistic assessment of whether a model can use historical materials knowledge to generate hypotheses for newer research directions. Figure~\ref{fig:dataset_overview}(a) shows the year distribution of the dataset, with the vertical dashed line indicating the 2025 split boundary.

\subsection{Journal Partition Distribution}

Figure~\ref{fig:dataset_overview}(b) presents the journal partition distribution for both the retrieval corpus and the test set. In the retrieval corpus, 36.9\% of papers are from Q1 journals and 63.1\% from Q2 journals. The test set has a higher Q1 ratio, with 71.7\% Q1 papers and 28.3\% Q2 papers. This reflects the construction of the temporally held-out set from recent high-impact materials-science studies, providing a challenging evaluation set for frontier hypothesis generation.

\subsection{HSRC Structured Reasoning Chains}

Each paper in HSRC-5000 is annotated with a Hierarchical Scientific Reasoning Chain (HSRC), which decomposes the materials-science reasoning process into five dimensions: Target~(T), Strategy~(S), Method~(M), Result~(R), and Heuristic~(U). Each dimension further contains fine-grained sub-dimensions:
\begin{itemize}
    \item \textbf{Target~(T)}: Object Purpose, Performance Target, Application Background;
    \item \textbf{Strategy~(S)}: Design Approach, Method Category;
    \item \textbf{Method~(M)}: Experimental Theory, Experimental Steps;
    \item \textbf{Result~(R)}: Performance Improvement, Structural Features, Mechanism Explanation;
    \item \textbf{Heuristic~(U)}: Empirical Patterns, Future Research Directions.
\end{itemize}

Figure~\ref{fig:dataset_overview}(c) summarizes the total extracted items across the five HSRC dimensions. The Result dimension yields the most items (57,890), reflecting the rich outcome descriptions commonly found in materials science papers. The Heuristic dimension contains the fewest items (24,613), since transferable design rules are often implicit and less consistently stated than experimental results.

\begin{figure}[htbp]
    \centering
    \includegraphics[width=0.85\linewidth]{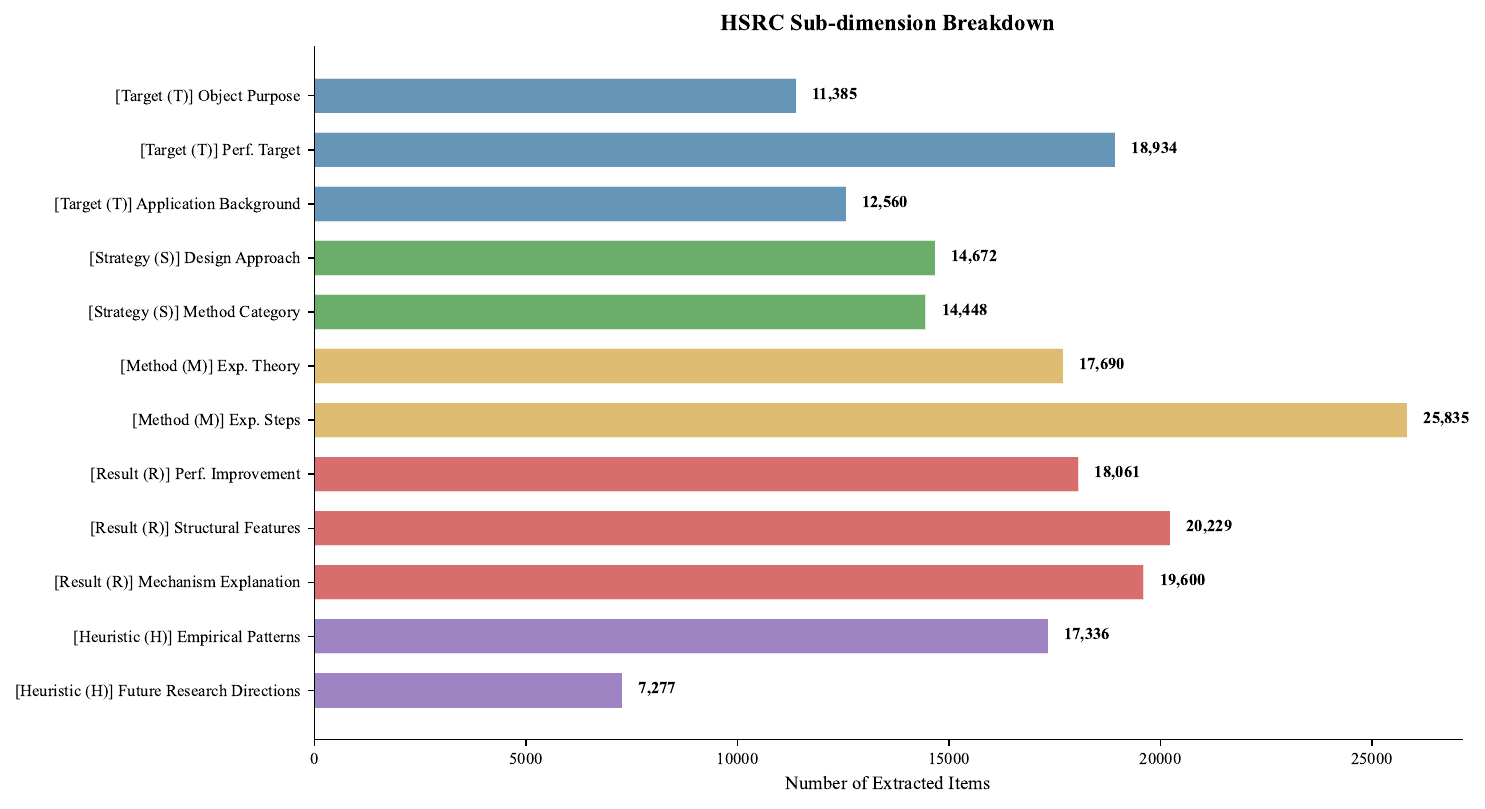}
    \caption{HSRC sub-dimension breakdown. Each sub-dimension is color-coded by its parent dimension: Target~(blue), Strategy~(green), Method~(amber), Result~(red), and Heuristic~(purple).}
    \label{fig:hsrc_subdimensions}
\end{figure}

Figure~\ref{fig:hsrc_subdimensions} provides a detailed breakdown of the sub-dimensions. Within the Target dimension, Performance Target (18,934) is the most frequently extracted sub-dimension, indicating that many materials science papers explicitly state performance-oriented goals. In the Method dimension, Experimental Steps (25,835) outnumber Experimental Theory (17,690), consistent with the experimentally driven nature of the field.

\begin{figure}[htbp]
    \centering
    \includegraphics[width=0.85\linewidth]{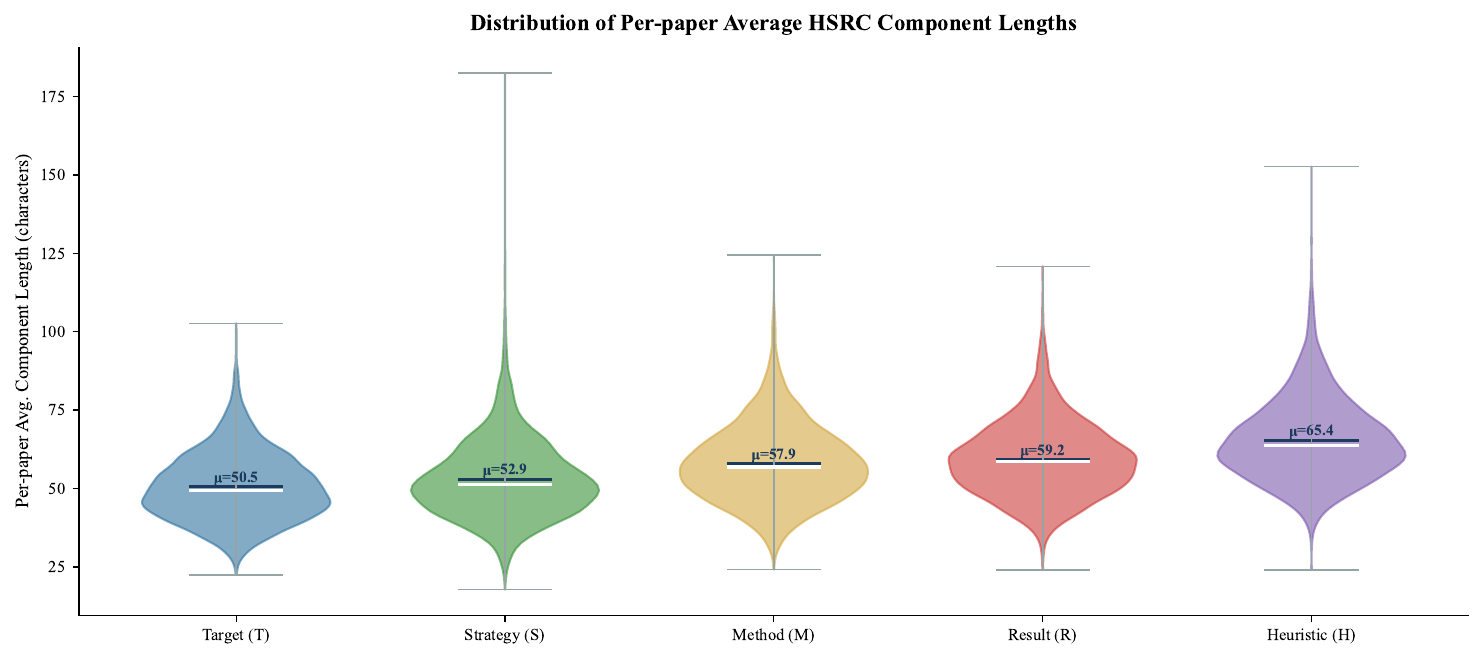}
    \caption{Distribution of per-paper average HSRC component lengths in characters across the five dimensions. Each violin represents the distribution of per-paper average component lengths; the dark horizontal line indicates the mean and the white line indicates the median.}
    \label{fig:hsrc_length}
\end{figure}

Figure~\ref{fig:hsrc_length} shows the distribution of per-paper average component lengths across the five HSRC dimensions. Heuristic components are the longest on average, followed by Result and Method components. This is expected because heuristic statements often summarize higher-level design principles or transferable insights, whereas Target and Strategy components tend to be shorter and more concise. In each violin, the dark horizontal line indicates the mean and the white line indicates the median.

\subsection{Annotation Validation and Missing Information}

Because HSRC-5000 is constructed at scale, we adopt a multi-stage validation strategy to improve extraction reliability and reduce hallucination. The initial reasoning-chain extraction is performed by Gemini-3-Flash and cross-checked by DeepSeek-V3.2.

We further conduct expert manual verification. Specifically, we randomly sample 300 extracted reasoning chains and ask one chemistry-trained graduate student to examine their factual grounding, dimensional correctness, and consistency with the source papers. The dimension-level extraction scores for \(T/S/M/R/U\) all exceed 85\%, and no major errors are observed.

To avoid speculative completion, we introduce an explicit missing-information mechanism. When a dimension cannot be reliably inferred from the source paper, the extractor outputs \texttt{Insufficient Information} rather than forcing a completion. Across all dimensions, the proportion of \texttt{Insufficient Information} labels is below 5\%. Most missing cases occur in the Heuristic dimension, which captures high-level transferable design rules and is naturally less explicit in some papers. Since the core Target--Strategy--Method--Result reasoning path remains intact in these cases, occasional Heuristic absence does not break the main reasoning logic. Samples with missing information in two or more dimensions are manually removed from the final dataset.

\subsection{Semantic Entity Extraction}

Beyond the structured reasoning chains, we extract four categories of domain-specific semantic entities from each paper: Materials, Applications, Experimental Methods, and Experimental Instruments. Placeholder entries, such as \texttt{Insufficient Information}, \texttt{N/A}, and \texttt{Unknown}, are filtered out during preprocessing. These categories are mention categories rather than mutually exclusive ontology classes; for example, terms such as XRD, SEM, and TEM may refer to either characterization techniques or corresponding instruments depending on context.

\begin{figure}[htbp]
    \centering
    \includegraphics[width=\linewidth]{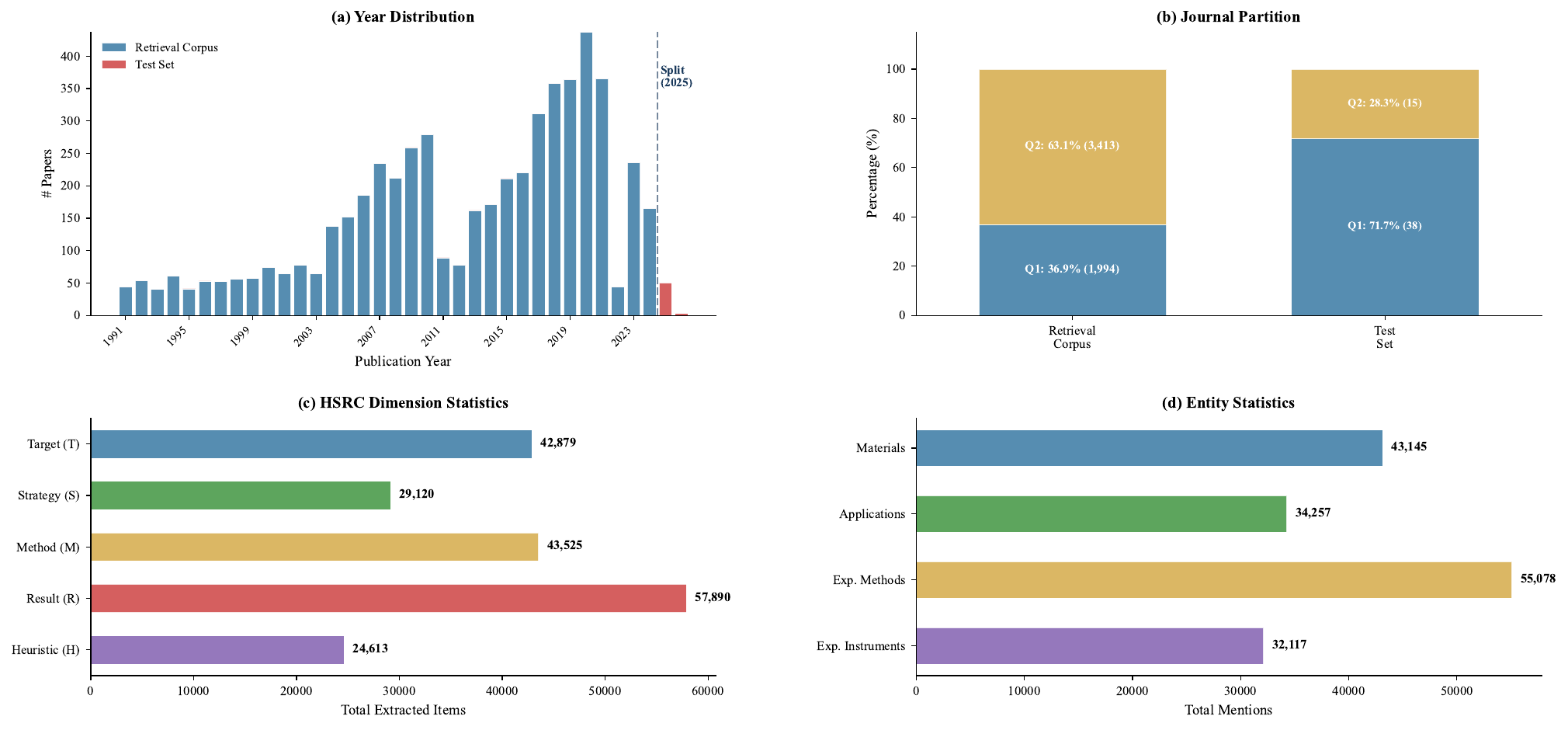}
    \caption{Overview of HSRC-5000. 
    (a) Year distribution of papers, with the vertical dashed line indicating the 2025 temporal split. 
    (b) Journal partition distribution, showing the Q1/Q2 ratio in the retrieval corpus and test set. 
    (c) Total extracted items across the five HSRC dimensions. 
    (d) Total entity mention counts across four semantic categories after filtering placeholder entries.}
    \label{fig:dataset_overview}
\end{figure}

Figure~\ref{fig:dataset_overview}(d) reports the total mention counts after filtering. Experimental Methods dominate with 55,078 mentions, followed by Materials (43,145), Applications (34,257), and Experimental Instruments (32,117).

\begin{figure}[htbp]
    \centering
    \includegraphics[width=\linewidth]{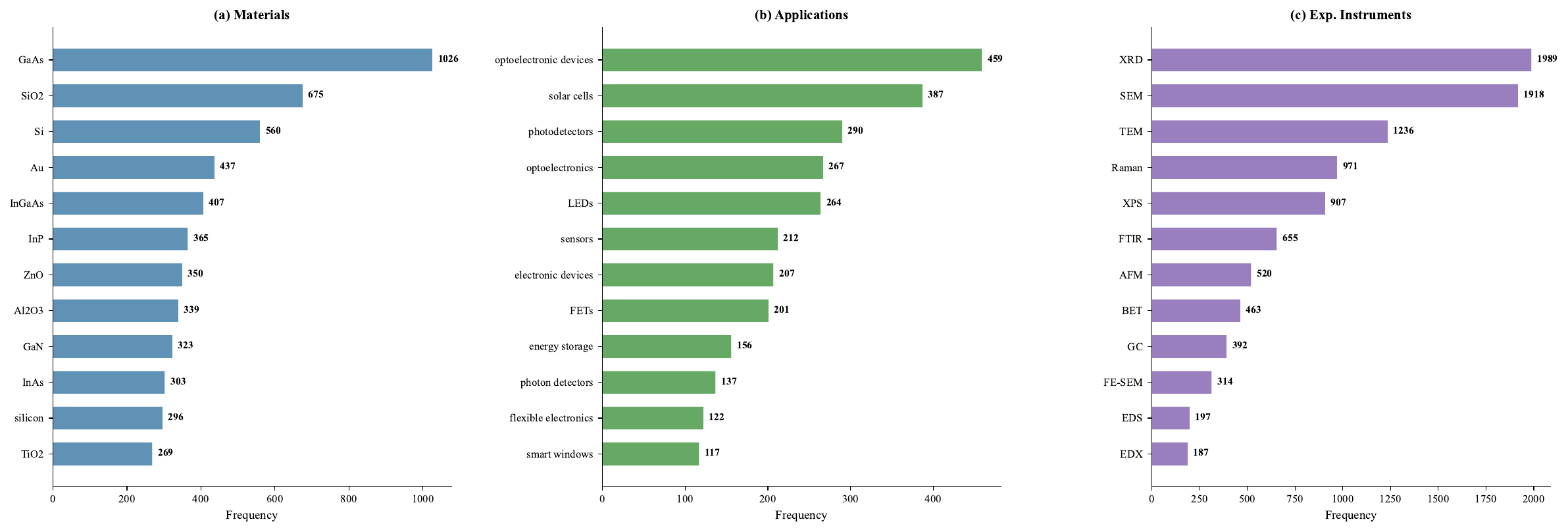}
    \caption{Top-12 most frequent entities in three representative semantic categories: 
    (a) Materials, (b) Applications, and (c) Experimental Instruments. Common abbreviations are used for instrument names, including XRD, SEM, TEM, FTIR, XPS, and FE-SEM.}
    \label{fig:keyword_frequency}
\end{figure}

Figure~\ref{fig:keyword_frequency} presents the top-12 most frequent entities in three representative categories. In Materials, GaAs (1,026) and SiO$_2$ (675) are the most prevalent, reflecting the dataset's coverage of semiconductor and oxide materials. In Applications, optoelectronic devices (459) and solar cells (387) are the dominant topics. For Experimental Instruments, XRD (1,989) and SEM (1,918) are the most frequently mentioned instruments, followed by TEM (1,236) and Raman (971). Common abbreviations are used for instrument names, including XRD, SEM, TEM, FTIR, XPS, and FE-SEM.

\subsection{Retrieval Corpus vs.\ Test Set Comparison}

\begin{figure}[htbp]
    \centering
    \includegraphics[width=\linewidth]{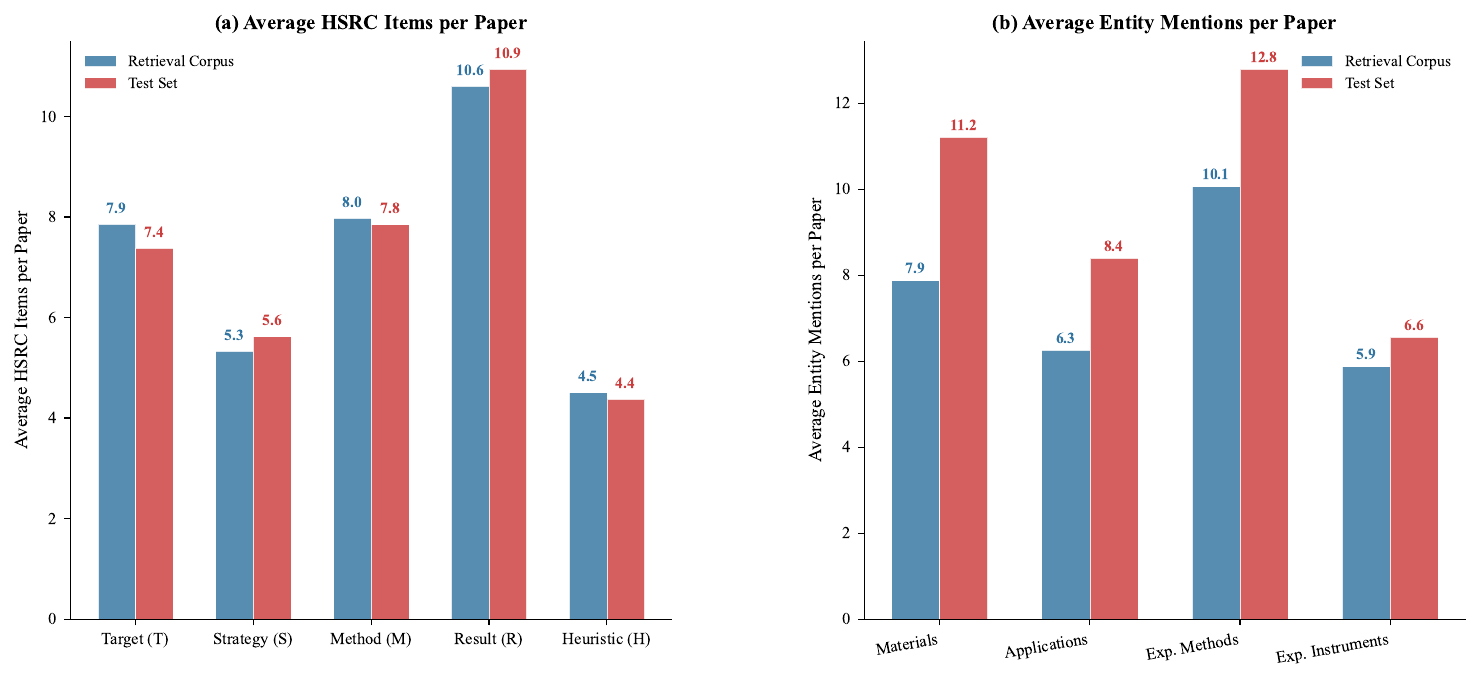}
    \caption{Comparison between the retrieval corpus and the test set. 
    (a) Average number of HSRC items per paper across the five dimensions. 
    (b) Average number of entity mentions per paper across four semantic categories.}
    \label{fig:dataset_comparison}
\end{figure}

Figure~\ref{fig:dataset_comparison} compares the retrieval corpus and the test set along two axes. Panel~(a) shows the average number of HSRC items per paper across the five dimensions. The two splits have broadly comparable HSRC item counts, with the test set showing slightly higher counts in the Strategy and Result dimensions. Panel~(b) compares the average number of entity mentions per paper, where the test set shows higher values across all four entity categories. This indicates that the held-out problems involve richer material systems, applications, methods, and instruments, making them a challenging evaluation set.

\subsection{Summary Statistics}

Table~\ref{tab:dataset_stats} provides a summary of HSRC-5000, including dataset scale, temporal split, journal partitions, HSRC dimension statistics, and semantic entity mention counts.

\begin{table}[htbp]
\centering
\small
\begin{tabularx}{\columnwidth}{@{}Xl@{}}
\toprule
Statistic & Value \\
\midrule
Total papers & 5,460 \\
Retrieval corpus & 5,407 papers before 2025 \\
Test set & 53 papers from 2025 onward \\
Publication span & 1991--2026 \\
Number of journals & 480 \\
Retrieval corpus JCR partition & Q1: 1,994; Q2: 3,413 \\
Test set JCR partition & Q1: 38; Q2: 15 \\
Target items & 42,879 \\
Strategy items & 29,120 \\
Method items & 43,525 \\
Result items & 57,890 \\
Heuristic items & 24,613 \\
Material mentions & 43,145 \\
Application mentions & 34,257 \\
Experimental method mentions & 55,078 \\
Experimental instrument mentions & 32,117 \\
\bottomrule
\end{tabularx}
\caption{Summary statistics of HSRC-5000.}
\label{tab:dataset_stats}
\end{table}

\section{Implementation Details of SAHE}
\label{app:sahe-details}

This appendix provides implementation details for Structure-Aware Hypothesis Evolution (SAHE). 
The implementation follows the main framework described in the main paper: given a materials-science research question, SAHE retrieves structured evidence from HSRG, initializes a population of candidate hypotheses, and iteratively improves them through dimension-aware mutation, constrained crossover, heuristic-guided fusion, and evaluation-driven selection.

\subsection{Structured Inputs and Retrieved Evidence}
\label{app:retrieved-evidence}

For each research question $q$, the system loads a retrieval record and a structured paper database. 
Each retrieved paper \(p\) is represented by the same HSRC tuple used in the main paper:
\[
\mathbf{z}_p=\langle T_p,S_p,M_p,R_p,U_p\rangle,
\]
where $T$, $S$, $M$, $R$, and $U$ denote Target, Strategy, Method, Result, and Heuristic, respectively.

The retrieval record contains several evidence groups, each corresponding to a different role in SAHE:
\begin{itemize}
    \item \textbf{Seed papers}: highly relevant papers used to initialize the hypothesis population;
    \item \textbf{Target-similar papers}: references used for target mutation;
    \item \textbf{Strategy-similar papers}: references used for strategy transplantation;
    \item \textbf{Method-similar papers}: references used for method recombination;
    \item \textbf{Same-material papers}: references sharing material entities with the query or current hypothesis, used for material-specific inspiration;
    \item \textbf{Heuristic sources}: papers whose heuristic components can guide high-level fusion.
\end{itemize}

The generated hypotheses are represented by the instantiated reasoning path
\[
I=(T\rightarrow S\rightarrow M\rightarrow R),
\]
while the Heuristic component is used as a control signal for guiding and constraining evolution rather than as a mandatory generated field in the final hypothesis.

\subsection{Overall Procedure}
\label{app:overall-procedure}

SAHE proceeds in three stages. 
First, it initializes a population from seed papers. 
For each seed paper, the LLM generates multiple candidate hypotheses grounded in the seed HSRC, and the evaluator retains the highest-scoring one. 
Second, the population undergoes multi-round evolution. 
Each round applies dimension-aware mutation, dimension-constrained crossover, heuristic-guided fusion, and elite selection. 
Third, after the final round, the system ranks the resulting population, forms a small candidate pool, and directly selects the final hypotheses from the highest-quality non-redundant candidates.

The final output for each question contains the selected hypotheses, their multi-dimensional scores, retrieved evidence, and lineage metadata recording how each hypothesis was generated and revised.

\subsection{Hyperparameters}
\label{app:evolution-hyperparameters}

Table~\ref{tab:evolution-hparams} reports the default configuration used in our experiments. 
The values are shared across methods unless otherwise specified.

\begin{table}[t]
\centering
\small
\begin{tabular}{lc}
\hline
Hyperparameter & Value \\
\hline
Candidates per seed paper & 3 \\
Evolution rounds & 2 \\
Elite ratio & 0.3 \\
Minimum elite count & 4 \\
Maximum crossover pairs per round & 3 \\
Final hypotheses per question & 3 \\
Final selection pool multiplier & 2 \\
Final similarity threshold & 0.75 \\
Deduplication similarity threshold & 0.95 \\
\hline
\end{tabular}
\caption{Default hyperparameters used by SAHE.}
\label{tab:evolution-hparams}
\end{table}

\paragraph{Scoring function.}
Each hypothesis is evaluated by an LLM-based evaluator under the same multi-dimensional protocol used in the main experiments. 
The evaluation considers Insightfulness, Novelty, Significance, and Design Quality. 
For implementation-level ranking, we use the average score:
\[
f(I)=
\frac{1}{4}
\sum_{d\in\mathcal{D}}\phi_d(I),
\qquad
\mathcal{D}=\{\mathrm{ins},\mathrm{nov},\mathrm{sig},\mathrm{des}\}.
\]

\paragraph{Structural consistency verifier.}
The LLM verifier receives the candidate \(I=(T,S,M,R)\) and its guiding heuristic \(U\), and checks the \(T\!\rightarrow\!S\), \(S\!\rightarrow\!M\), and \(M\!\rightarrow\!R\) dependencies together with compatibility between \(I\) and \(U\). It returns a structured score, a binary decision \(C_{\mathrm{str}}(I,U)=\mathbb{I}[s_{\mathrm{str}}\geq\tau]\), and a list of logical gaps. A failed candidate is revised once using these gaps and rechecked; candidates that fail again are discarded.

\paragraph{Elite selection.}
At the end of each evolution round, the enlarged population is sorted by $f(I)$ and truncated to an elite subset:
\[
n_{\mathrm{elite}}
=
\min\left(
|\mathcal{P}|,
\max\left(
\lfloor r|\mathcal{P}|\rfloor,
m
\right)
\right),
\]
where $r$ is the elite ratio and $m$ is the minimum elite count.

\subsection{Initialization}
\label{app:initialization}

Let $\mathcal{S}=\{P_1,\dots,P_K\}$ denote the retrieved seed papers for question $q$. 
For each seed paper $P_k$, the LLM generates $C$ candidate hypotheses:
\[
\{\tilde{I}_{k,1},\dots,\tilde{I}_{k,C}\}.
\]
Each candidate is evaluated immediately, and the highest-scoring candidate is retained:
\[
I_k^{(0)}
=
\arg\max_{\tilde{I}_{k,j}}
s(\tilde{I}_{k,j}).
\]
The initial population is therefore:
\[
\mathcal{P}^{(0)}
=
\{I_1^{(0)},\dots,I_K^{(0)}\}.
\]

This design ensures that the initial population contains one strong hypothesis derived from each seed paper, rather than being dominated by a single highly retrieved paper.

\subsection{Dimension-Aware Mutation}
\label{app:mutation}

In each evolution round, every hypothesis in the current population is considered for mutation. 
Given a parent hypothesis $I$, the system selects one mutation operator and one reference paper from the corresponding evidence group. 
To encourage exploration, the implementation tracks papers already used in each hypothesis lineage and avoids repeatedly applying the same reference within the same dimension.

SAHE uses four mutation operators:

\paragraph{Target mutation.}
This operator uses a target-similar paper to refine, narrow, expand, or redirect the research objective. 
After modifying the Target component, the downstream Strategy, Method, and Result fields are adjusted to preserve structural consistency.

\paragraph{Strategy transplant.}
This operator introduces an alternative design rationale from a strategy-similar paper. 
Before transplantation, the LLM checks whether the candidate strategy is compatible with the current target. 
If it is incompatible, the original hypothesis is retained.

\paragraph{Method recombination.}
This operator uses a method-similar paper to replace, merge, or adapt the Method component. 
The recombined method must remain executable under the current material system and must support the intended result.

\paragraph{Material-specific inspiration.}
This operator uses same-material evidence to inject material-specific processing, characterization, or mechanism-level knowledge. 
It is designed to introduce domain-specific novelty while preserving consistency with the material system.

If mutation succeeds, the child hypothesis is evaluated and added to the candidate pool for the current round. 
If no meaningful improvement is found, the parent hypothesis remains unchanged.

\subsection{Dimension-Constrained Crossover}
\label{app:crossover}

After mutation, SAHE performs crossover when at least two hypotheses are available. 
Parent pairs are selected based on both quality and complementarity. 
For each selected pair $(I_a,I_b)$, the system chooses one crossover dimension:
\[
d\in\{T,S,M,R\}.
\]

Crossover is performed at the dimension level rather than over arbitrary text spans. 
For example, if $d=S$, the strategy component of one parent is exchanged with that of the other parent, and the remaining fields are repaired to restore a coherent Target--Strategy--Method--Result chain. 
This design prevents crossover from becoming unconstrained text mixing and makes the operation compatible with the structured HSRC representation.

Each crossover produces up to two child hypotheses, which are subsequently evaluated and added to the candidate pool.

\subsection{Heuristic-Guided Fusion}
\label{app:heuristic-fusion}

In addition to mutation and crossover, SAHE uses the Heuristic component as a high-level control signal. 
For each hypothesis, the system collects heuristic statements from papers associated with its lineage, including seed papers and references used in previous mutation or crossover steps. 
Candidate heuristics are ranked by their lexical and semantic relevance to the current Target, Strategy, and Method components.

The fusion step is intentionally conservative. 
A heuristic is applied only if it provides a clear mechanism-level improvement, such as a more general design principle, a stronger materials-processing rationale, or a better explanation of the expected result. 
When accepted, heuristic fusion typically modifies one primary component while minimally repairing the remaining chain. 
This prevents heuristic fusion from rewriting the entire hypothesis and helps preserve lineage interpretability.

\subsection{Evaluation, Deduplication, and Final Selection}
\label{app:selection}

Each newly generated hypothesis is evaluated along the multi-dimensional criteria described above. 
The evaluator returns both scalar scores and short textual feedback. 
Scores are used for ranking, while feedback is used to guide later refinement.

At the end of each round, the population is sorted by average score and truncated by elite selection. 
Semantic deduplication is then applied to remove near-duplicate hypotheses and maintain diversity. 
After $T$ evolution rounds, the final population is sorted again, and a small candidate pool is constructed:
\[
n_{\mathrm{pool}}
=
\min\left(
N,
\max\left(
n_{\mathrm{final}},
n_{\mathrm{final}}\cdot \lambda
\right)
\right),
\]
where $N$ is the population size, $n_{\mathrm{final}}$ is the number of hypotheses to return, and $\lambda$ is the final selection pool multiplier.

The final hypotheses are selected from this prescreened pool using the same four evaluation dimensions, together with non-redundancy. 
If the final selector returns fewer hypotheses than required, the remaining slots are filled by the highest-ranked non-duplicate candidates.

\subsection{Prompting Protocol}
\label{app:prompting-protocol}

All LLM calls follow a structured JSON-based prompting protocol. 
Each prompt contains: 
(1) a role-specific system instruction, 
(2) the research question and relevant structured evidence, 
(3) explicit constraints on the target operation, and 
(4) a requirement to return only a valid JSON object. 
Invalid or incomplete JSON outputs are retried automatically.

Table~\ref{tab:prompt-modules} summarizes the prompt modules used by the default SAHE pipeline.

\begin{table*}[t]
\centering
\small
\begin{tabular}{p{2.8cm}p{2.0cm}p{5.2cm}p{5.2cm}}
\hline
Module & Temperature & Inputs & Output \\
\hline
Seed initialization & 0.1 & Question; seed paper HSRC & Candidate $T,S,M,R$ hypothesis \\
Mutation selection & 0.3 & Current hypothesis; mutation evidence groups & Operator and reference paper \\
Target mutation & 0.4 & Question; current hypothesis; target-similar paper & Revised $T,S,M,R$ chain \\
Strategy transplant & 0.4 & Question; current hypothesis; strategy-similar paper & Compatibility decision and revised chain \\
Method recombination & 0.4 & Question; current hypothesis; method-similar paper & Revised $T,S,M,R$ chain \\
Material inspiration & 0.4 & Question; current hypothesis; same-material paper & Revised $T,S,M,R$ chain \\
Crossover selection & 0.3 & Current population with scores & Parent pairs and crossover dimension \\
Dimension crossover & 0.4 & Two parent hypotheses; selected dimension & One or two child hypotheses \\
Heuristic fusion & 0.4 & Current hypothesis; candidate heuristics & Fusion decision and revised chain \\
Evaluation & 0.1 & Question; hypothesis chain & Scores and short feedback \\
Final selection & 0.1 & Question; score-ranked candidate pool & Selected hypothesis IDs \\
\hline
\end{tabular}
\caption{Prompt modules used in the default SAHE pipeline.}
\label{tab:prompt-modules}
\end{table*}

\subsection{Algorithm Summary}
\label{app:algorithm-summary}

Algorithm~\ref{alg:sahe-appendix} summarizes the implemented SAHE procedure.

\begin{algorithm}[t]
\small
\caption{Implemented Structure-Aware Hypothesis Evolution}
\label{alg:sahe-appendix}
\begin{algorithmic}[1]
\REQUIRE Research question $q$, HSRG retrieval results, population size parameters
\STATE Retrieve seed papers and dimension-specific evidence groups.
\STATE Convert each retrieved paper into an HSRC tuple $\langle T,S,M,R,U\rangle$.
\FOR{each seed paper $P_k$}
    \STATE Generate $C$ candidate hypotheses grounded in $P_k$.
    \STATE Evaluate candidates and retain the highest-scoring one.
\ENDFOR
\STATE Initialize population $\mathcal{P}^{(0)}$ with retained seed-derived hypotheses.
\FOR{$g=1$ to $T$}
    \STATE Apply dimension-aware mutation to each hypothesis in $\mathcal{P}^{(g-1)}$.
    \STATE Apply dimension-constrained crossover to selected parent pairs.
    \STATE Apply conservative heuristic-guided fusion using lineage heuristics.
    \STATE Evaluate all newly generated hypotheses.
    \STATE Apply elite selection and semantic deduplication to obtain $\mathcal{P}^{(g)}$.
\ENDFOR
\STATE Rank the final population and construct a prescreened candidate pool.
\STATE Directly select the final non-redundant hypotheses.
\RETURN Final hypotheses with scores and lineage metadata.
\end{algorithmic}
\end{algorithm}


\newtcblisting{promptbox}[1][]{%
  colback=gray!5,
  colframe=gray!50!black,
  listing only,
  breakable,
  listing options={
    basicstyle=\ttfamily\small,
    breaklines=true,
    columns=fullflexible
  },
  title=#1,
  fonttitle=\bfseries
}

\section{Full Prompt Templates}
\label{app:full-prompts}

This section lists the full prompt templates used in the implementation. We group them into four categories: initialization, evaluation, mutation/crossover operators, and selection. Placeholders such as \texttt{\{question\}} and \texttt{\{target\}} denote runtime-filled slots.

\subsection{Initialization Prompt}

\begin{promptbox}[Prompt G1: System Prompt for Seed-Idea Generation]
You are an experienced materials science researcher. Generate innovative research ideas based on existing literature.

CRITICAL: You MUST respond with ONLY a valid JSON object. No explanations, no thinking process, no markdown - just pure JSON.
Example of correct response format:
{"Target": "...", "Strategy": "...", "Method": "...", "Result": "..."}
\end{promptbox}

\begin{promptbox}[Prompt G2: Seed-Idea Generation Template (\texttt{IDEA\_FROM\_PAPER})]
Generate a novel research idea by creatively adapting insights from the seed paper.

## Research Question
{question}

## Seed Paper (Reference)
Paper ID: {paper_id}
Title: {title}
Target: {target}
Strategy: {strategy}
Method: {method}
Result: {result}
Heuristic: {heuristic}

## Task
Generate ONE research idea that:
1. **Addresses the research question** (primary goal)
2. **Creatively adapts** insights from the seed paper (not direct copying)
3. **Shows clear innovation**: new target angle, novel strategy, or improved method
4. **Is scientifically feasible** with realistic experimental design
5. **Maintains logical consistency**: Target -> Strategy -> Method -> Result

**Innovation Guidelines:**
- Apply the seed paper's strategy to a different target
- Combine the seed paper's method with new approaches
- Address limitations or extend scope of the seed paper
- Do NOT simply restate the seed paper's idea

## Output Format (JSON)
{
    "Target": "Specific research objective - what problem you aim to solve and why it matters",
    "Strategy": "High-level approach or scientific principle to achieve the target",
    "Method": "Detailed experimental/computational methods: materials, synthesis, characterization, parameters",
    "Result": "Expected outcomes with quantitative metrics, and how they address the research question"
}

Respond ONLY with JSON.
\end{promptbox}

\subsection{Evaluation Prompts}

\begin{promptbox}[Prompt E1: System Prompt for Evaluation]
You are a harsh but fair reviewer for top materials science journals.
If a first-year graduate student could propose it without reading literature, novelty and insightfulness must be <=3.
\end{promptbox}

\begin{promptbox}[Prompt E2: Score-Only Evaluation (\texttt{SCORE\_ONLY\_EVALUATION})]
Evaluate this materials science research idea.

## Research Question
{question}

## Research Idea
Target: {target}
Strategy: {strategy}
Method: {method}
Result: {result}

## Rules
1. If this idea is obvious or common sense, novelty and insightfulness must be <=3.
2. If it is truly trivial, all four scores should be <=3.
3. Good Q2+ level research usually scores 7-8.
4. Use the full 1-10 scale.

## What To Score
- Insightfulness: depth of mechanism or non-obvious reasoning
- Novelty: originality beyond standard textbook ideas
- Significance: importance and breadth of potential impact
- Design Quality: rigor, specificity, and credibility of the method and validation plan

Give one short reason for each dimension.

## Output Format (JSON)
{
    "insightfulness": <1.00-10.00>,
    "insightfulness_reason": "...",
    "novelty": <1.00-10.00>,
    "novelty_reason": "...",
    "significance": <1.00-10.00>,
    "significance_reason": "...",
    "design_quality": <1.00-10.00>,
    "design_quality_reason": "..."
}

Respond ONLY with JSON.
\end{promptbox}

\begin{promptbox}[Prompt E3: Comprehensive Evaluation (\texttt{COMPREHENSIVE\_EVALUATION})]
Evaluate this materials science research idea with STRICT standards.

## Research Question
{question}

## Research Idea
Target: {target}
Strategy: {strategy}
Method: {method}
Result: {result}

---

## CRITICAL SCORING RULES

### Rule 1: Common Sense = LOW SCORE
If a graduate student could propose this WITHOUT reading literature:
- **Novelty score MUST be <= 3**
- **Insightfulness score MUST be <= 3**

### Rule 2: Published Research = HIGH SCORE
Ideas from published Q2+ papers typically score:
- Insightfulness: 6+
- Novelty: 6+
- Significance: 6+
- Design Quality: 6+

### Rule 3: Use FULL Scale
- 1-2: Trivial/flawed
- 3-4: Common sense or minor variation
- 5-6: Some merit but limited
- 7-8: Good research (Q2+ level)
- 9-10: Exceptional/breakthrough

---

## SCORING RUBRIC

### 1. Insightfulness (1.00-10.00)

**9-10 (Exceptional)**: Reveals hidden mechanism, reframes problem, profound insight
**7-8 (Good)**: Non-obvious understanding, goes beyond textbook logic - Q2 baseline
**5-6 (Moderate)**: Correct reasoning but expected, some depth
**3-4 (Weak)**: Surface-level, mostly common knowledge
**1-2 (Trivial)**: Flawed logic or completely obvious

### 2. Novelty (1.00-10.00)

**9-10 (Breakthrough)**: New paradigm, first of its kind
**7-8 (Original)**: Creative twist, non-obvious combination - Q2 baseline
**5-6 (Incremental)**: Some novelty but mostly known approaches
**3-4 (Derivative)**: Minor variation on standard methods
**1-2 (Common Sense)**: Textbook approach, any graduate student could propose

### 3. Significance (1.00-10.00)

**9-10 (Transformative)**: Enables new field/applications
**7-8 (High)**: Broad impact, could shift subfield thinking - Q2 baseline
**5-6 (Moderate)**: Meaningful but narrow contribution
**3-4 (Limited)**: Incremental improvement, limited interest
**1-2 (Trivial)**: Negligible impact

### 4. Design Quality (1.00-10.00)

**9-10 (Elegant)**: Innovative design, comprehensive validation
**7-8 (Well-designed)**: Specific methods, clear validation - Q2 baseline
**5-6 (Adequate)**: Reasonable but lacks specifics
**3-4 (Vague)**: Generic methods, unclear validation
**1-2 (Poor)**: No clear experimental plan

---

## COMMON SENSE CHECK

**Question: Could a FIRST-YEAR GRADUATE STUDENT propose this WITHOUT reading any papers on this topic?**

Examples of COMMON SENSE (Novelty <=3, Insightfulness <=3):
- "Use doping to tune bandgap"
- "Make it nanostructured for more surface area"
- "Add a protective layer for stability"
- "Optimize temperature for better performance"
- "Use a known method A for material B"

Examples of NON-COMMON SENSE:
- Specific mechanism insight not obvious from textbooks
- Creative combination that requires deep domain knowledge
- Novel approach that experts would find surprising

**If this is common sense, ALL scores MUST be <=3.**

---

## Output Format (JSON)
{
    "insightfulness": <1.00-10.00>,
    "insightfulness_reason": "One short sentence explaining the insightfulness score",
    "novelty": <1.00-10.00>,
    "novelty_reason": "One short sentence explaining the novelty score",
    "significance": <1.00-10.00>,
    "significance_reason": "One short sentence explaining the significance score",
    "design_quality": <1.00-10.00>,
    "design_quality_reason": "One short sentence explaining the design quality score",
    "suggestions": [
        "Specific actionable suggestion 1",
        "Specific actionable suggestion 2"
    ]
}

Respond ONLY with JSON.
\end{promptbox}

\begin{promptbox}[Prompt E4: Logic Consistency Evaluation (\texttt{LOGIC\_CONSISTENCY\_EVALUATION})]
Evaluate the logical consistency of this research idea.

## Research Idea
Target: {target}
Strategy: {strategy}
Method: {method}
Result: {result}

## Heuristic Guidance
{heuristic}

## Evaluation Focus
1. Does the Strategy logically address the Target?
2. Does the Method properly implement the Strategy?
3. Can the Method realistically achieve the expected Result?
4. Is there any logical gap or contradiction?
5. Is the reasoning chain compatible with the Heuristic guidance?

## Output Format (JSON)
{
    "score": <0-10>,
    "is_consistent": true | false,
    "t_to_s_connection": "Analysis of Target-to-Strategy connection",
    "s_to_m_connection": "Analysis of Strategy-to-Method connection",
    "m_to_r_connection": "Analysis of Method-to-Result connection",
    "heuristic_compatibility": "Analysis of consistency with the Heuristic guidance",
    "gaps": ["List of logical gaps if any"],
    "overall_assessment": "Brief overall assessment"
}

Respond ONLY with JSON.
\end{promptbox}

\begin{promptbox}[Prompt E5: Evaluate-and-Improve (\texttt{EVALUATE\_AND\_IMPROVE})]
Evaluate this materials science research idea with STRICT standards, then improve it if needed.

## Research Question
{question}

## Research Idea
Target: {target}
Strategy: {strategy}
Method: {method}
Result: {result}

---

## CRITICAL SCORING RULES

### Rule 1: Common Sense = LOW SCORE
If a graduate student could propose this WITHOUT reading literature:
- **Novelty score MUST be <= 3**
- **Insightfulness score MUST be <= 3**

### Rule 2: Published Research = HIGH SCORE
Ideas from published Q2+ papers typically score:
- Insightfulness: 6+
- Novelty: 6+
- Significance: 6+
- Design Quality: 6+

### Rule 3: Use FULL Scale
- 1-2: Trivial/flawed
- 3-4: Common sense or minor variation
- 5-6: Some merit but limited
- 7-8: Good research (Q2+ level)
- 9-10: Exceptional/breakthrough

---

## SCORING RUBRIC

### 1. Insightfulness (1.00-10.00)

**9-10 (Exceptional)**: Reveals hidden mechanism, reframes problem, profound insight
**7-8 (Good)**: Non-obvious understanding, goes beyond textbook logic - Q2 baseline
**5-6 (Moderate)**: Correct reasoning but expected, some depth
**3-4 (Weak)**: Surface-level, mostly common knowledge
**1-2 (Trivial)**: Flawed logic or completely obvious

### 2. Novelty (1.00-10.00)

**9-10 (Breakthrough)**: New paradigm, first of its kind
**7-8 (Original)**: Creative twist, non-obvious combination - Q2 baseline
**5-6 (Incremental)**: Some novelty but mostly known approaches
**3-4 (Derivative)**: Minor variation on standard methods
**1-2 (Common Sense)**: Textbook approach, any graduate student could propose

### 3. Significance (1.00-10.00)

**9-10 (Transformative)**: Enables new field/applications
**7-8 (High)**: Broad impact, could shift subfield thinking - Q2 baseline
**5-6 (Moderate)**: Meaningful but narrow contribution
**3-4 (Limited)**: Incremental improvement, limited interest
**1-2 (Trivial)**: Negligible impact

### 4. Design Quality (1.00-10.00)

**9-10 (Elegant)**: Innovative design, comprehensive validation
**7-8 (Well-designed)**: Specific methods, clear validation - Q2 baseline
**5-6 (Adequate)**: Reasonable but lacks specifics
**3-4 (Vague)**: Generic methods, unclear validation
**1-2 (Poor)**: No clear experimental plan

---

## COMMON SENSE CHECK

**Question: Could a FIRST-YEAR GRADUATE STUDENT propose this WITHOUT reading any papers on this topic?**

Examples of COMMON SENSE (Novelty <=3, Insightfulness <=3):
- "Use doping to tune bandgap"
- "Make it nanostructured for more surface area"
- "Add a protective layer for stability"
- "Optimize temperature for better performance"
- "Use a known method A for material B"

Examples of NON-COMMON SENSE:
- Specific mechanism insight not obvious from textbooks
- Creative combination that requires deep domain knowledge
- Novel approach that experts would find surprising

**If this is common sense, ALL scores MUST be <=3.**

---

## TASK

1. Evaluate the idea and assign scores
2. If any score is below 6, provide improved version
3. If all scores >= 6, keep original

## Output Format (JSON)
{
    "original_scores": {
        "insightfulness": <1.00-10.00>,
        "novelty": <1.00-10.00>,
        "significance": <1.00-10.00>,
        "design_quality": <1.00-10.00>
    },
    "needs_improvement": true | false,
    "improved_idea": {
        "Target": "Improved target (only if needs_improvement=true)",
        "Strategy": "Improved strategy (only if needs_improvement=true)",
        "Method": "Improved method (only if needs_improvement=true)",
        "Result": "Improved result (only if needs_improvement=true)"
    },
    "final_scores": {
        "insightfulness": <1.00-10.00>,
        "novelty": <1.00-10.00>,
        "significance": <1.00-10.00>,
        "design_quality": <1.00-10.00>
    }
}

Respond ONLY with JSON.
\end{promptbox}

\subsection{Mutation Prompts}

\begin{promptbox}[Prompt M1: System Prompt for Mutation]
You are a creative materials science researcher skilled at:
- Identifying transferable concepts across different research areas
- Adapting strategies and methods to new contexts
- Finding novel combinations of existing approaches

Your task is to help evolve research ideas through various mutation operations.
Always maintain scientific rigor while being creative.
\end{promptbox}

\begin{promptbox}[Prompt M2: Mutation-Operator Selection (\texttt{SELECT\_MUTATION\_OPERATION})]
Given the current research idea and available reference papers, select the best mutation operation.

## Current Idea
Target: {target}
Strategy: {strategy}
Method: {method}
Result: {result}

## Available Operations and Reference Papers

### 1. Target Mutation (Similar Target Papers)
{similar_target_papers}

### 2. Strategy Transplant (Similar Strategy Papers)
{similar_strategy_papers}

### 3. Method Recombination (Similar Method Papers)
{similar_method_papers}

### 4. Material Inspiration (Same Material Papers)
{same_material_papers}

## Task
Select the BEST mutation operation and paper combination that would most improve this idea.
If no operation would meaningfully improve the idea, you can choose "none".

## Output Format (JSON)
{
    "operation": "target_mutation" | "strategy_transplant" | "method_recombination" | "material_inspiration" | "none",
    "selected_paper_index": 1
}

Respond ONLY with JSON.
\end{promptbox}

\begin{promptbox}[Prompt M3: Target Mutation (\texttt{TARGET\_MUTATION})]
Mutate the Target dimension of the research idea using insights from a similar-target paper.

## Research Question
{question}

## Current Idea
Target: {current_target}
Strategy: {current_strategy}
Method: {current_method}
Result: {current_result}

## Reference Paper (Similar Target)
Paper ID: {ref_paper_id}
Title: {ref_title}
Target: {ref_target}
Strategy: {ref_strategy}

## Task
Modify the current idea's Target by incorporating insights from the reference paper.
You may:
- Expand the scope of the target
- Add complementary objectives
- Refine the target definition
- Combine perspectives from both sources

Then adjust Strategy/Method/Result to maintain logical consistency.

## Output Format (JSON)
{
    "Target": "Modified target incorporating insights from reference",
    "Strategy": "Adjusted strategy (if needed)",
    "Method": "Adjusted method (if needed)",
    "Result": "Adjusted expected results"
}

Respond ONLY with JSON.
\end{promptbox}

\begin{promptbox}[Prompt M4: Strategy Transplant (\texttt{STRATEGY\_TRANSPLANT})]
Transplant a strategy from a reference paper to the current idea.

## Research Question
{question}

## Current Idea
Target: {current_target}
Strategy: {current_strategy}
Method: {current_method}
Result: {current_result}

## Reference Paper (Different Strategy)
Paper ID: {ref_paper_id}
Title: {ref_title}
Target: {ref_target}
Strategy: {ref_strategy}
Method: {ref_method}

## Task
1. First check if the reference strategy is COMPATIBLE with the current target
   - Consider material systems, physical/chemical constraints
   - Assess whether the strategy can address the target problem

2. If compatible, transplant the strategy and adapt the method/result accordingly
3. If NOT compatible, explain why and keep the original idea

## Output Format (JSON)
{
    "is_compatible": true | false,
    "Target": "Same as current (or slightly adjusted)",
    "Strategy": "Transplanted strategy (or original if not compatible)",
    "Method": "Adapted method to implement the strategy",
    "Result": "Expected results with new strategy"
}

Respond ONLY with JSON.
\end{promptbox}

\begin{promptbox}[Prompt M5: Method Recombination (\texttt{METHOD\_RECOMBINATION})]
Recombine methods from a reference paper with the current idea.

## Research Question
{question}

## Current Idea
Target: {current_target}
Strategy: {current_strategy}
Method: {current_method}
Result: {current_result}

## Reference Paper (Similar Result/Method)
Paper ID: {ref_paper_id}
Title: {ref_title}
Strategy: {ref_strategy}
Method: {ref_method}
Result: {ref_result}

## Task
Recombine methods from both sources. You can:
- Completely replace the current method with the reference method
- Merge specific steps from both methods
- Use the reference method as a complementary approach
- Adapt the reference method to fit the current strategy

## Output Format (JSON)
{
    "Target": "Same as current",
    "Strategy": "Same or slightly adjusted",
    "Method": "Recombined method description",
    "Result": "Updated expected results"
}

Respond ONLY with JSON.
\end{promptbox}

\begin{promptbox}[Prompt M6: Material Inspiration (\texttt{MATERIAL\_INSPIRATION})]
Draw inspiration from how similar materials are processed in other contexts.

## Research Question
{question}

## Current Idea
Target: {current_target}
Strategy: {current_strategy}
Method: {current_method}
Result: {current_result}

## Reference Paper (Same Material System)
Paper ID: {ref_paper_id}
Title: {ref_title}
Target: {ref_target}
Strategy: {ref_strategy}
Method: {ref_method}
Result: {ref_result}

## Extracted Materials
{extracted_materials}

## Task
The reference paper works with similar materials. Extract insights about:
- How the material is processed/synthesized
- What characterization methods work well
- What challenges exist and how they were addressed
- What unexpected behaviors or properties were found

Apply relevant insights to improve the current idea.

## Output Format (JSON)
{
    "Target": "Same or refined based on material insights",
    "Strategy": "Same or improved with material-specific considerations",
    "Method": "Enhanced with material processing insights",
    "Result": "Updated with realistic material behavior expectations"
}

Respond ONLY with JSON.
\end{promptbox}

\subsection{Crossover and Fusion Prompts}

\begin{promptbox}[Prompt C1: System Prompt for Crossover and Fusion]
You are an expert at synthesizing research ideas from multiple sources.
Your task is to combine ideas while maintaining logical consistency.
Each dimension (Target, Strategy, Method, Result) must form a coherent chain after crossover.
\end{promptbox}

\begin{promptbox}[Prompt C2: Crossover-Pair Selection (\texttt{SELECT\_CROSSOVER\_PAIRS})]
Given a set of research ideas, select the best pairs for crossover.

## Ideas

{ideas_list}

## Task
Select pairs of ideas that would benefit from crossover.
Good pairs should have:
- Complementary strengths
- Compatible research directions
- Potential for meaningful combination

## Output Format (JSON)
{
    "pairs": [
        {
            "idea_a_index": 1,
            "idea_b_index": 2,
            "crossover_dimension": "target" | "strategy" | "method" | "result"
        }
    ]
}

Respond ONLY with JSON.
\end{promptbox}

\begin{promptbox}[Prompt C3: Dimension Crossover (\texttt{DIMENSION\_CROSSOVER})]
Perform dimension crossover between two ideas.

## Research Question
{question}

## Idea A (id: {idea_a_id})
Target: {idea_a_target}
Strategy: {idea_a_strategy}
Method: {idea_a_method}
Result: {idea_a_result}

## Idea B (id: {idea_b_id})
Target: {idea_b_target}
Strategy: {idea_b_strategy}
Method: {idea_b_method}
Result: {idea_b_result}

## Crossover Dimension: {crossover_dimension}

## Task
Create TWO new ideas by swapping the {crossover_dimension} dimension:
1. New Idea 1: Idea A with Idea B's {crossover_dimension}
2. New Idea 2: Idea B with Idea A's {crossover_dimension}

After swapping, adjust other dimensions to maintain logical consistency.

## Output Format (JSON)
{
    "new_idea_1": {
        "base": "A",
        "Target": "...",
        "Strategy": "...",
        "Method": "...",
        "Result": "..."
    },
    "new_idea_2": {
        "base": "B",
        "Target": "...",
        "Strategy": "...",
        "Method": "...",
        "Result": "..."
    }
}

Respond ONLY with JSON.
\end{promptbox}

\begin{promptbox}[Prompt C4: Heuristic Fusion (\texttt{HEURISTIC\_FUSION})]
Use heuristic knowledge to improve a research idea.

## Research Question
{question}

## Current Idea
Target: {target}
Strategy: {strategy}
Method: {method}
Result: {result}

## Heuristic Knowledge Candidates from Related Papers
{heuristics}

## Task
1. Be conservative. Default to rejection unless the heuristics provide a clear, specific, mechanism-level improvement.
2. Reject fusion if the heuristics are only loosely related, mainly add trendy keywords/materials, mostly restate the current idea, or make the idea more complex without improving mechanism, design, or validation.
3. Reject fusion if the current idea is already strong and the heuristics do not add genuinely new information.
4. If YES: first select the single best heuristic candidate to use. Only select one unless a second candidate is absolutely necessary and strongly complementary.
5. If YES: apply only a focused improvement that materially strengthens the idea.
6. If the benefit is ambiguous, set `should_fuse` to false.
7. **CRITICAL**: If applying, maintain logical consistency based on what you modify:
   - If you modify **Target** -> adjust Strategy, Method, Result accordingly
   - If you modify **Strategy** -> keep Target unchanged, adjust Method and Result
   - If you modify **Method** -> keep Target and Strategy unchanged, adjust Result
   - If you modify **Result** -> keep Target, Strategy, Method unchanged
8. Prefer changing at most ONE primary dimension in a substantive way. Do not rewrite the entire idea unless truly necessary.

## Output Format (JSON)
{
    "should_fuse": true | false,
    "reason": "Short reason for accepting or rejecting fusion",
    "selected_heuristic_indices": [1],
    "Target": "Improved target (only if should_fuse=true)",
    "Strategy": "Improved strategy (only if should_fuse=true)",
    "Method": "Improved method (only if should_fuse=true)",
    "Result": "Improved result (only if should_fuse=true)"
}

Respond ONLY with JSON.
\end{promptbox}

\subsection{Selection Prompts}

\begin{promptbox}[Prompt S1: System Prompt for Selection]
You are an impartial judge evaluating research ideas.
Make decisions based on scientific merit, novelty, and feasibility.
Be objective and justify all decisions.
\end{promptbox}

\begin{promptbox}[Prompt S2: Final Selection (\texttt{FINAL\_SELECTION})]
Select the top {n} ideas from the candidate set.

## Research Question
{question}

## Candidate Ideas

{ideas_list}

## Task
Select the {n} BEST ideas based on:
1. Overall quality and merit
2. Diversity of approaches
3. Potential impact
4. Feasibility
5. Avoid semantic redundancy; if two ideas are highly similar, keep only the stronger one

## Output Format (JSON)
{
    "selected_ids": ["id1", "id2", ...]
}

Respond ONLY with JSON.
\end{promptbox}

\subsection{Implemented but Non-Default Auxiliary Prompt}

\begin{promptbox}[Prompt C5: Multi-Source Fusion (\texttt{MULTI\_SOURCE\_FUSION})]
Synthesize a new idea from multiple source ideas.

## Research Question
{question}

## Source Ideas

{source_ideas}

## Task
Create a synthesized idea that:
1. Combines the best elements from each source
2. Maintains logical consistency
3. Is more than just a simple combination - shows synthesis

## Output Format (JSON)
{
    "Target": "Synthesized target",
    "Strategy": "Synthesized strategy",
    "Method": "Synthesized method",
    "Result": "Synthesized expected results"
}

Respond ONLY with JSON.
\end{promptbox}

\begin{promptbox}[Prompt C6: Joint Select-and-Crossover (\texttt{SELECT\_AND\_CROSSOVER})]
Given a set of research ideas, select the best pairs for crossover and generate new ideas.

## Research Question
{question}

## Ideas

{ideas_list}

## Task
1. Select pairs with complementary strengths and compatible directions
2. For each pair, choose the best dimension to crossover
3. Generate TWO new ideas per pair by swapping that dimension

## Output Format (JSON)
{
    "crossovers": [
        {
            "idea_a_index": 1,
            "idea_b_index": 2,
            "dimension": "target" | "strategy" | "method" | "result",
            "new_idea_1": {
                "base": "A",
                "Target": "...",
                "Strategy": "...",
                "Method": "...",
                "Result": "..."
            },
            "new_idea_2": {
                "base": "B",
                "Target": "...",
                "Strategy": "...",
                "Method": "...",
                "Result": "..."
            }
        }
    ]
}

Respond ONLY with JSON.
\end{promptbox}

\section{Implementation Details for Ablations and External Baselines}
\label{app:ablation_variants}

This appendix specifies the implementation choices used in the ablation study. The comparisons separate the contribution of structured retrieval from access to literature alone, population-based evolution from local rewriting, and heuristic guidance from the remaining search controller.

\subsection{Shared Experimental Controls}

All variants are evaluated on the same 53 temporally held-out research problems and use the same pre-2025 retrieval corpus of 5,407 papers. Each method receives only the manually constructed research question for the target problem; the corresponding held-out paper is excluded from the accessible literature. All methods generate hypotheses in the same four-field format: \textit{Target}, \textit{Strategy}, \textit{Method}, and \textit{Result}.

Unless an ablation explicitly removes evolutionary search, we use the same SAHE configuration as the full model: three candidates per seed, two evolution rounds, an elite ratio of $0.3$, a minimum of four elites, at most three crossover pairs per round, and three final hypotheses. The same generation backbone and evaluation protocol are used across ablation variants. These controls ensure that retrieval comparisons change the organization of evidence rather than the literature budget, search capacity, or language-model capacity.

\begin{table*}[t]
\centering
\small
\setlength{\tabcolsep}{5pt}
\begin{tabularx}{\textwidth}{p{0.19\textwidth}p{0.22\textwidth}p{0.24\textwidth}X}
\toprule
\textbf{Variant} & \textbf{Retrieval input} & \textbf{Generation/search procedure} & \textbf{What is removed} \\
\midrule
HSRG + one-shot & HSRG-aligned evidence summaries & one-pass generation of three hypotheses & iterative evaluation, mutation, crossover, and population selection \\
RAG + SAHE & paper-level dense retrieval over title--abstract text & full multi-round SAHE search & dimension-aligned HSRG retrieval \\
HSRG + Eval (No SAHE) & same HSRG evidence as the full system & two rounds of evaluator-guided rewriting & mutation, crossover, and population-level elimination \\
HSRG + SAHE, w/o U & same HSRG evidence as the full system & full search except heuristic-guided fusion & the heuristic-guided fusion branch \\
\bottomrule
\end{tabularx}
\caption{Summary of the ablation variants and the component removed in each comparison.}
\label{tab:ablation_variant_summary}
\end{table*}

\subsection{Standard RAG Backend}

The RAG + SAHE variant uses a domain-specific dense retriever constructed over the same historical literature available to HSRG. Table~\ref{tab:rag_backend} summarizes its implementation.

\begin{table}[t]
\centering
\small
\setlength{\tabcolsep}{4pt}
\begin{tabularx}{\columnwidth}{p{0.34\columnwidth}X}
\toprule
\textbf{Component} & \textbf{Setting} \\
\midrule
Retrieval corpus & 5,407 papers published before 2025 \\
Retrieval unit & One paper per index entry \\
Indexed content & Paper title concatenated with abstract \\
Embedding model & \texttt{m3rg-iitd/matscibert} \\
Query & Raw research question \\
Similarity function & Cosine similarity \\
Index/ranking strategy & Exact ranking over all paper embeddings \\
Retrieval budget & Top-10 papers \\
Threshold filtering & None; fixed Top-10 budget \\
Embedding reuse & Corpus embeddings precomputed and cached \\
\bottomrule
\end{tabularx}
\caption{Implementation of the standard RAG backend used by RAG + SAHE.}
\label{tab:rag_backend}
\end{table}

\paragraph{Retrieval granularity and indexing.}
We use paper-level rather than passage-level retrieval. Each paper is represented by a single embedding of its title and abstract, which prevents the RAG control from accessing the HSRC decomposition used by HSRG. At inference time, the research question is encoded with the same MatSciBERT model, cosine similarity is computed against every corpus embedding, and the ten highest-ranked papers are returned. The implementation performs exact exhaustive ranking rather than approximate nearest-neighbor search. Precomputed embeddings avoid repeated encoding but do not change retrieval scores or rankings.

This design provides a substantive domain-specific RAG control without introducing the structure under evaluation. It uses the complete historical corpus and the same literature budget, but treats each paper as an undifferentiated semantic unit. HSRG instead retrieves evidence through dimension-aligned neighborhoods.

\subsection{Retrieval-Focused Variants}

\paragraph{RAG + SAHE.}
RAG + SAHE replaces only the HSRG retrieval layer. The raw research question retrieves the Top-10 papers using the backend above. To keep the downstream controller unchanged, the same retrieved set is supplied to every operator-facing evidence channel, including Target mutation, Strategy transplant, Method recombination, and Material-specific inspiration. The channel labels preserve the interface expected by SAHE, but no dimension-specific retrieval is performed.

Population initialization, dimension-aware operators, crossover, heuristic-guided fusion, elite selection, deduplication, and final selection otherwise follow the full-model protocol. This comparison therefore tests whether organizing evidence by HSRC role provides benefits beyond strong domain-specific semantic retrieval.

\paragraph{HSRG + one-shot.}
HSRG + one-shot retains the structured evidence retrieved by HSRG but removes population-based search. The HSRG evidence is organized into concise Target--Strategy--Method--Result summaries and provided to the generator together with the research question. The generator produces three hypotheses in a single pass.

This variant excludes mutation, crossover, heuristic-guided fusion, elite selection, and iterative population evolution. It therefore isolates whether structured retrieval alone is sufficient or whether the retrieved reasoning components must be further composed through SAHE.

\subsection{Search-Controller Ablations}

\paragraph{HSRG + Eval (No SAHE).}
This variant retains the same HSRG evidence and, whenever available, the same initialized population as the full model. It replaces population evolution with two rounds of evaluator-guided rewriting. In each round, every current hypothesis is critiqued and locally revised, but no new branch is created, no hypotheses are crossed, and no intermediate candidates are eliminated. Deduplication and final selection remain unchanged. The comparison therefore isolates population-based exploration from iterative local refinement.

\paragraph{HSRG + SAHE, w/o U.}
This variant retains HSRG retrieval, dimension-aware mutation, crossover, elite selection, and final post-processing, but disables heuristic-guided fusion. To prevent heuristic information from entering indirectly through inherited lineages, the search is restarted from a pre-heuristic population and candidates whose ancestry already contains heuristic-derived operations are excluded. The remaining mutation and crossover schedule is unchanged.

\subsection{Reproduction of External Baselines}

GraphRAG, MOOSE-Chem, and DeepScientist are reproduced from their publicly released GitHub implementations. We preserve each method's released retrieval and hypothesis-generation workflow rather than replacing it with our RAG backend or SAHE operators. Interface adaptations provide the same held-out research questions and pre-2025 literature, use the common generation backbone where model substitution is supported, request three final hypotheses, and convert outputs into a common evaluation schema. All resulting hypotheses are evaluated by the same judges and rubric.

Thus, method-specific operations---including GraphRAG's graph-based local-to-global retrieval, MOOSE-Chem's inspiration screening and iterative hypothesis development, and DeepScientist's hypothesis-generation workflow---remain those of the released systems, while the input, temporal knowledge boundary, output count, and evaluation protocol are standardized.

\subsection{Summary}

The ablation design varies three factors independently. HSRG + one-shot retains structured retrieval but removes evolutionary search; RAG + SAHE retains the complete search controller but replaces dimension-aligned HSRG retrieval with paper-level dense retrieval; and the remaining variants remove population-based evolution or heuristic guidance while preserving structured evidence. Together with the external baselines, these settings distinguish the effects of literature access, evidence organization, and structured evolutionary reasoning.

\section{Backbone Robustness Analysis}
\label{app:backbone_robustness}

To examine whether the effectiveness of SAHE depends on a particular generation backbone, we further evaluate the compared methods using two open-source backbones, Qwen-32B and Qwen-8B. All generated hypotheses are evaluated by DeepSeek-V4-Pro under the same four-dimensional protocol used in the main experiments: Insightfulness, Novelty, Significance, and Design Quality. The Overall score is computed as the average of the four dimensions.

Table~\ref{tab:backbone_robustness} shows that \textbf{HSRG + SAHE} remains the best-performing method under both Qwen backbones. With Qwen-32B, the full method achieves an Overall score of 6.11, outperforming MOOSE-Chem (5.86), HSRG + SAHE w/o U (5.33), HSRG + Eval (5.21), and RAG + SAHE (5.10). With Qwen-8B, the performance gaps become narrower, but HSRG + SAHE still achieves the highest Overall score of 5.60, slightly above MOOSE-Chem (5.58) and RAG + SAHE (5.44). This indicates that the advantage of SAHE is not limited to the strongest proprietary backbone used in the main experiments.

The comparison with the main DeepSeek-evaluated results further reveals an important trend. The Overall score of \textbf{HSRG + SAHE} increases from 5.60 with Qwen-8B to 6.11 with Qwen-32B, and reaches 7.55 with GPT-5.1 in the main experiment. This suggests that our framework benefits from stronger reasoning backbones. SAHE does not merely impose a fixed template on the generation process; instead, its target mutation, strategy transplant, method recombination, heuristic-guided fusion, and consistency repair steps require the backbone model to understand dependencies among reasoning components. Stronger backbones can therefore exploit the structured search space more effectively, leading to higher-quality hypotheses.

The ablation trends are also consistent with the main results. First, replacing HSRG with standard vector retrieval weakens performance: RAG + SAHE remains below HSRG + SAHE under both Qwen-32B and Qwen-8B, supporting the benefit of structure-aware retrieval. Second, removing heuristic-guided fusion reduces Overall performance, especially with Qwen-32B, where HSRG + SAHE drops from 6.11 to 5.33. This again supports the role of heuristic guidance as a high-level signal for scientific abstraction and cross-component alignment. Third, HSRG + Eval (No SAHE) remains below the full model, showing that evaluator-guided revision alone is less effective than population-based evolution with structured operators.

Overall, these results complement the main experiments reported in the main paper. Across proprietary and open-source backbones, HSRG + SAHE consistently achieves the strongest Overall performance. The increasing gains with stronger backbones further suggest that the proposed framework is especially effective when the underlying model has sufficient reasoning capacity to execute structure-aware operations, while still providing useful guidance for smaller open-source models.

\begin{table*}[t]
\centering
\small
\setlength{\tabcolsep}{5pt}
\begin{tabular}{@{}lccccc@{}}
\toprule
\multicolumn{6}{c}{\textbf{Generation Backbone: Qwen-32B}} \\
\cmidrule(lr){1-6}
\textbf{Method} & Ins. & Nov. & Sig. & Des. & Avg. \\
\midrule
GraphRAG & 3.94 & 3.54 & 5.84 & 4.65 & 4.49 \\
DeepScientist & 4.32 & 4.16 & 5.78 & 5.14 & 4.85 \\
MOOSE-Chem & 5.16 & 5.13 & 6.19 & \textbf{6.96} & 5.86 \\
HSRG + one-shot & 3.90 & 3.85 & 5.56 & 4.59 & 4.47 \\
HSRG + Eval (No SAHE) & 4.58 & 4.18 & 6.06 & 6.03 & 5.21 \\
RAG + SAHE & 4.59 & 4.44 & 6.02 & 5.33 & 5.10 \\
HSRG + SAHE, w/o U & 4.77 & 4.67 & 6.15 & 5.74 & 5.33 \\
HSRG + SAHE & \textbf{5.93} & \textbf{5.31} & \textbf{7.17} & 6.04 & \textbf{6.11} \\
\midrule
\multicolumn{6}{c}{\textbf{Generation Backbone: Qwen-8B}} \\
\cmidrule(lr){1-6}
\textbf{Method} & Ins. & Nov. & Sig. & Des. & Avg. \\
\midrule
GraphRAG & 3.52 & 3.17 & 5.35 & 3.75 & 3.95 \\
DeepScientist & 3.55 & 3.14 & 5.17 & 4.92 & 4.19 \\
MOOSE-Chem & 4.98 & 4.85 & 6.06 & \textbf{6.42} & 5.58 \\
HSRG + one-shot & 3.36 & 3.07 & 5.11 & 4.25 & 3.95 \\
HSRG + Eval (No SAHE) & 4.15 & 3.89 & 5.93 & 5.12 & 4.77 \\
RAG + SAHE & 4.97 & \textbf{4.95} & 6.80 & 5.02 & 5.44 \\
HSRG + SAHE, w/o U & 3.94 & 3.41 & 6.31 & 4.07 & 4.43 \\
HSRG + SAHE & \textbf{5.28} & 4.92 & \textbf{7.02} & 5.20 & \textbf{5.60} \\
\bottomrule
\end{tabular}
\caption{Backbone robustness analysis with Qwen-32B and Qwen-8B. All scores are evaluated by DeepSeek-V4-Pro. Ins., Nov., Sig., Des., and Avg. denote Insightfulness, Novelty, Significance, Design Quality, and Overall, respectively.}
\label{tab:backbone_robustness}
\end{table*}

\section{Fine-Grained Analysis of Structure-Aware Evolution}
\label{app:operator_ablation}

This appendix complements the main results and ablation analysis in the main paper with a finer-grained analysis of the search process inside SAHE. While the main paper compares complete system variants, this section asks a more mechanistic question: which parts of the structured evolutionary controller contribute to the final improvement, and how do they interact? Following the organization of the SAHE method section, we analyze dimension-aware evolutionary operators, crossover restricted to whole-dimension exchanges, heuristic-guided fusion, and the selection process that converts intermediate proposals into final hypotheses.

We analyze the search logs from the main experimental run. Each intermediate candidate is evaluated along the same four dimensions used in the experimental protocol, namely Insightfulness, Novelty, Significance, and Design Quality, and the scalar search fitness is their average. Thus, the analysis is performed in the same quality space as the main results, while focusing on the signal that drives selection during evolution.

\subsection{Why Operator-Level Analysis Is Needed}

The high-level ablations in the main paper isolate the contributions of structured retrieval, population-based search, and heuristic guidance. However, SAHE is not a monolithic text-level iteration step. Its controller follows the same decomposition introduced in the method section. First, dimension-aware evolutionary operators operate on specific HSRC dimensions using graph-aligned evidence: Target mutation draws from Target-level evidence in \(\mathcal{N}_{T}(q)\), Strategy transplant from alternative design principles in \(\mathcal{N}_{S}(q)\), Method recombination from Method-level evidence in \(\mathcal{N}_{M}(q)\), and Material-specific inspiration from entity-linked material neighborhoods \(\mathcal{N}_{\mathrm{mat}}(q)\). Second, SAHE performs crossover restricted to whole-dimension exchanges, recombining complete HSRC dimensions between parent hypotheses rather than mixing free-form text. Third, heuristic-guided fusion uses the heuristic component \(U\) as a high-level control signal to regulate the joint evolution of \(T\), \(S\), \(M\), and \(R\).

This design follows a simple principle: scientific hypothesis generation requires both dimension-specific exploration and quality-preserving recombination. A free-form rewrite operator would mix all HSRC dimensions at once, making it difficult to control whether the model is changing the research objective, the design strategy, the experimental method, or the expected result. By contrast, HSRC exposes these dimensions explicitly, and HSRG provides dimension-specific evidence neighborhoods. SAHE then operates on one part of the reasoning chain at a time and lets selection decide which proposals should survive.

The analysis below supports this division of labor. Dimension-aware evolutionary operators supply diverse candidate directions from HSRG neighborhoods; crossover and heuristic-guided fusion are more frequently responsible for the strongest candidates in each round; elite selection converts these positive-tail proposals into a steadily improving population.

\subsection{Evaluation Protocol for the Fine-Grained Analysis}

For each evaluated child candidate, the log records the operator that generated it, its parent hypothesis id(s), four-dimensional scores, and overall score. We compute the operator gain as
\[
\Delta = f(x_{\mathrm{child}}) - \frac{1}{|\mathcal{P}|}\sum_{x_p \in \mathcal{P}} f(x_p),
\]
where \(f(\cdot)\) is the average of Insightfulness, Novelty, Significance, and Design Quality, and \(\mathcal{P}\) is the set of parent hypotheses. This is a deliberately conservative comparison: parent hypotheses have already passed through elite selection and therefore are strong baselines. Consequently, the average one-step delta should not be interpreted as the total value of an operator. In an evolutionary search procedure, an operator is valuable if it produces a sufficiently rich positive tail that selection can retain. We therefore report both conservative mean delta and selection-relevant statistics: improvement rate, positive-tail gain, best gain, round-winning share, and final-lineage footprint.

\subsection{Dimension-Aware Operators and Positive-Tail Contributions}

Table~\ref{tab:operator_contribution_full} summarizes the contribution of the dimension-aware evolutionary operators together with crossover and heuristic-guided fusion. The most informative columns are the improvement rate, the conditional gain among improving proposals \((\Delta^+)\), and the best observed gain. These quantify whether a component supplies useful candidates to the population even when many exploratory proposals are filtered out.

\begin{table*}[t]
\centering
\small
\setlength{\tabcolsep}{4pt}
\begin{tabular}{p{3.2cm}p{4.8cm}rrrrrr}
\toprule
Operator & Evidence source / dimension & \#Eval. & Mean child & Mean \(\Delta\) & Impr.(\%) & Mean \(\Delta^+\) & Best \(\Delta\) \\
\midrule
Target mutation & \(\mathcal{N}_{T}(q)\): Target-level evidence & 78 & 7.34 & -0.356 & 23.1 & +0.199 & +0.550 \\
Strategy transplant & \(\mathcal{N}_{S}(q)\): alternative design principles & 510 & 7.32 & -0.403 & 21.8 & +0.345 & +1.450 \\
Method recombination & \(\mathcal{N}_{M}(q)\): Method-level evidence & 536 & 7.27 & -0.464 & 18.5 & +0.341 & +1.075 \\
Material-specific inspiration & \(\mathcal{N}_{\mathrm{mat}}(q)\): material/entity evidence & 373 & 7.22 & -0.603 & 17.7 & +0.338 & +1.225 \\
Crossover (restricted to whole-dimension exchanges) & population-level dimension exchange & 632 & \textbf{7.65} & \textbf{-0.100} & \textbf{38.8} & +0.328 & +1.425 \\
Heuristic-guided fusion & heuristic-guided consolidation & 1283 & 7.23 & -0.329 & 29.5 & \textbf{+0.331} & \textbf{+1.750} \\
\bottomrule
\end{tabular}
\caption{Operator-level contribution on the held-out test problems. Fitness is the mean of Insightfulness, Novelty, Significance, and Design Quality. \(\Delta\) compares each child against the mean fitness of its parent(s); \(\Delta^+\) averages only improving children.}
\label{tab:operator_contribution_full}
\end{table*}

The results show a clear division of labor. Crossover is the most reliable exploitation component: it has the highest child quality (7.65), the smallest conservative loss against elite parents, and the highest improvement rate (38.8\%). This is expected because it is restricted to complete HSRC-dimension exchanges between already competitive hypotheses, preserving much of their scientific coherence.

Heuristic-guided fusion provides a complementary function. Although not every fusion improves its parent, it produces the largest observed gain (+1.75) and one of the strongest positive-tail gains (+0.331). This supports the design choice of representing heuristics explicitly: transferable principles are especially useful when they can be selectively injected into an otherwise promising hypothesis rather than used as undifferentiated context. This operator-level evidence is consistent with the main ablation in which removing the heuristic dimension degrades the full model.

The four dimension-aware evolutionary operators are best understood as graph-aligned exploration mechanisms. Their purpose is not to monotonically improve an already elite parent at every application; rather, they introduce alternatives along a controlled reasoning dimension. Strategy transplant and Method recombination are especially useful under this pattern: when they improve, their average gains are +0.345 and +0.341, respectively, close to the gains of the recombination mechanisms. Material-specific inspiration is more selective, but it anchors exploration in the semantic entity layer of HSRG and still produces positive-tail candidates up to +1.225.

\subsection{Which Operators Produce the Best Candidates?}

A useful way to evaluate an evolutionary operator is to ask how often it produces the best child in an evolution round. This focuses on the candidates that selection is most likely to keep. Table~\ref{tab:operator_round_winners} reports which operator produces the highest-scoring child across the evolution rounds.

\begin{table}[t]
\centering
\small
\begin{tabularx}{\columnwidth}{@{}Xrr@{}}
\toprule
Operator & Rounds won & Share(\%) \\
\midrule
Target mutation & 3 & 2.8 \\
Strategy transplant & 14 & 13.2 \\
Method recombination & 13 & 12.3 \\
Material-specific inspiration & 3 & 2.8 \\
Crossover (restricted to whole-dimension exchanges) & 35 & \textbf{33.0} \\
Heuristic-guided fusion & 38 & \textbf{35.8} \\
\bottomrule
\end{tabularx}
\caption{Source of the best child in each evolution round.}
\label{tab:operator_round_winners}
\end{table}

Crossover and heuristic-guided fusion together generate the best child in 68.8\% of all evolution rounds. This is strong evidence that the later stages of SAHE are not merely increasing surface fluency: they actively combine structured reasoning components into higher-scoring hypotheses. At the same time, dimension-aware evolutionary operators account for 31.1\% of round winners, showing that controlled graph-based exploration remains necessary. Without these graph-conditioned proposals, the population would lack the diversity needed for crossover and heuristic-guided fusion to be effective.

\subsection{Crossover by HSRC Dimension}

SAHE restricts crossover to whole-dimension exchanges between parent hypotheses. Table~\ref{tab:crossover_dimension} decomposes its effect by the swapped HSRC dimension.

\begin{table}[t]
\centering
\small
\begin{tabular}{lrrr}
\toprule
Swapped dimension & \#Eval. & Mean \(\Delta\) & Impr.(\%) \\
\midrule
Target & 128 & -0.210 & 28.1 \\
Strategy & 460 & \textbf{-0.066} & \textbf{42.2} \\
Method & 38 & -0.154 & 34.2 \\
Result & 6 & -0.058 & 33.3 \\
\bottomrule
\end{tabular}
\caption{Crossover by swapped HSRC dimension.}
\label{tab:crossover_dimension}
\end{table}

Strategy exchange is the most reliable form of crossover, with the smallest conservative delta and the highest improvement rate. This matches the intuition behind HSRC: the Strategy component captures the design principle that mediates between a research target and an experimental method. It is therefore transferable across related hypotheses, while still constraining downstream choices. Target exchange is more aggressive because changing the research objective often requires substantial adjustment of the remaining chain. The result-exchange count is small, so we do not over-interpret that row.

This dimension-level evidence supports the design of SAHE as a structured search procedure. The benefit of crossover comes not from arbitrary textual mixing, but from exchanging semantically meaningful HSRC dimensions.

\subsection{Where Do Successful Proposals Improve?}

The previous tables show which operators contribute useful candidates to the population. We further examine successful proposals only, i.e., children whose overall fitness exceeds that of their parent(s). This positive-tail view is aligned with elite selection: weaker proposals are discarded, while the selected improvements determine how the population moves. Table~\ref{tab:positive_tail_axis_gains} reports the average per-axis gain among these improving children.

\begin{table*}[t]
\centering
\small
\begin{tabular}{lrrrrr}
\toprule
Operator & \#Improved & Insightfulness & Novelty & Significance & Design Quality \\
\midrule
Target mutation & 18 & +0.133 & +0.378 & +0.200 & +0.083 \\
Strategy transplant & 111 & \textbf{+0.491} & \textbf{+0.742} & +0.077 & +0.068 \\
Method recombination & 99 & +0.406 & +0.685 & +0.074 & +0.198 \\
Material-specific inspiration & 66 & +0.482 & +0.627 & +0.146 & +0.097 \\
Crossover (restricted to whole-dimension exchanges) & 245 & +0.336 & +0.521 & \textbf{+0.191} & +0.263 \\
Heuristic-guided fusion & 378 & +0.362 & +0.496 & +0.186 & \textbf{+0.280} \\
\bottomrule
\end{tabular}
\caption{Per-axis gains among improving children.}
\label{tab:positive_tail_axis_gains}
\end{table*}

Successful dimension-aware evolutionary operators primarily improve Insightfulness and Novelty, which is consistent with their function of introducing new Target, Strategy, Method, or material-specific evidence from HSRG. Strategy transplant has the strongest positive-tail novelty gain (+0.742), suggesting that transferring design principles is especially effective for producing less obvious hypothesis directions. Method recombination and Material-specific inspiration show similar novelty-oriented gains, while also improving Insightfulness. Crossover and heuristic-guided fusion show a more balanced profile: both improve all four axes, with heuristic-guided fusion producing the strongest Design Quality gain (+0.280). This supports the interpretation that dimension-aware mutation expands the search frontier, whereas crossover and heuristic-guided fusion consolidate promising proposals into better-designed hypotheses.

\subsection{Population-Level Effect of Selection}

The previous tables analyze individual proposals. The key question, however, is whether the overall evolutionary process improves the population. Here, fitness is computed as the average of the four evaluation dimensions, \(\frac{1}{4}(\mathrm{Insightfulness}+\mathrm{Novelty}+\mathrm{Significance}+\mathrm{Design\ Quality})\). Table~\ref{tab:population_trajectory} shows that this population-level fitness increases throughout evolution.

\begin{table}[t]
\centering
\small
\begin{tabular}{lrr}
\toprule
Stage & Mean best & Mean population \\
\midrule
Initial population & \(8.189 \pm 0.036\) & \(7.613 \pm 0.055\) \\
Round 1 & \(8.284 \pm 0.029\) & \(7.827 \pm 0.043\) \\
Round 2 & \(8.346 \pm 0.025\) & \(7.930 \pm 0.035\) \\
Final selected & \(8.341 \pm 0.025\) & \(\textbf{8.248} \pm 0.026\) \\
\bottomrule
\end{tabular}
\caption{Fitness trajectory across evolution stages.}
\label{tab:population_trajectory}
\end{table}

The mean population fitness increases from 7.613 to 8.248, a gain of +0.635, while the best individual also improves from 8.189 to 8.346 during evolution. This trajectory clarifies why the operator-level deltas should be interpreted through the lens of selection. Individual operators generate a broad set of proposals around already strong parents; elite selection filters this proposal set and raises the population distribution. The final stage further increases the mean quality because the final selection module retains the highest-ranked non-duplicate hypotheses.

This trajectory clarifies how the components interact during search. The improvement does not come from a single operator acting in isolation. It comes from the interaction between HSRG-provided structured evidence, dimension-aware evolutionary operators, heuristic-guided fusion, and elite and final selection over the resulting population.

\subsection{Final-Lineage Footprint}

Finally, we trace the generation history of the 159 final selected hypotheses. Table~\ref{tab:final_lineage_footprint} reports how often each operator appears in the lineage of a final hypothesis.

\begin{table}[t]
\centering
\small
\begin{tabularx}{\columnwidth}{@{}Xrr@{}}
\toprule
Operator & Final count & Coverage(\%) \\
\midrule
Heuristic-guided fusion & 58 & \textbf{36.5} \\
Crossover (restricted to whole-dimension exchanges) & 52 & \textbf{32.7} \\
Method recombination & 23 & 14.5 \\
Strategy transplant & 22 & 13.8 \\
Material-specific inspiration & 10 & 6.3 \\
Target mutation & 6 & 3.8 \\
\bottomrule
\end{tabularx}
\caption{Operator footprint in final selected hypotheses.}
\label{tab:final_lineage_footprint}
\end{table}

The final lineages confirm the round-level analysis: heuristic-guided fusion and crossover are the dominant sources of selected evolved hypotheses. At the same time, 73\% of final hypotheses pass through at least one evolutionary operator, while the remaining 27\% are high-quality HSRG-seeded hypotheses retained directly by selection. This behavior is consistent with the design of SAHE: the search process can preserve a strong retrieved seed when it is already competitive, and can evolve it when structured operations produce a better alternative.

\subsection{Summary}

The fine-grained ablation supports three conclusions.

First, the components are functionally differentiated in the same way as the SAHE method design. Dimension-aware evolutionary operators provide dimension-specific exploration from HSRG neighborhoods; crossover provides reliable recombination of structured HSRC dimensions; heuristic-guided fusion supplies high-upside consolidation through transferable design principles.

Second, the gains of SAHE are selection-mediated. Since operators act on already strong parents, average one-step deltas are conservative. The meaningful signal is the positive tail: improving proposals achieve gains up to +1.75, crossover and heuristic-guided fusion produce the best child in 68.8\% of rounds, and final population fitness rises by +0.635.

Third, the graph structure and search structure reinforce each other. HSRG organizes evidence around explicit reasoning components, while SAHE uses those components as the units of mutation, crossover, and fusion. This explains why the full model outperforms both generic RAG with the same search controller and evaluation-only refinement with the same structured evidence in the main experiments.

Together, these results show that HSRG + SAHE is not simply a stronger prompt or a longer text-level iteration chain. Its advantage comes from a structured evolutionary mechanism in which graph-aligned operators generate diverse scientific proposals and selection converts their positive tail into higher-quality final hypotheses.

\section{Case Studies on Controllable Hypothesis Evolution}
\label{app:controllability_cases}

The main paper argues that hypothesis generation should be treated as structured reasoning rather than as unconstrained text generation. This appendix examines the claim at the level of individual hypotheses. The purpose is not to showcase additional successful outputs, but to show how SAHE's component-aware operators make the reasoning process inspectable and controllable. Target, Strategy, Method, and Result define the generated reasoning path, while the Heuristic component \(U\) supplies transferable guidance through heuristic-guided fusion.

Across the cases, the baselines often retrieve relevant concepts, but they do not consistently preserve the dependency path from research objective to design principle, experimental execution, and expected outcome. SAHE improves these cases not by adding more details, but by selecting an operator whose reasoning scope is aligned with the relevant HSRC dimension, then enforcing cross-component consistency in the resulting reasoning chain.

\subsection{Structuring an Under-Identified Method While Preserving the Target}

\paragraph{Task.}
The first case concerns lead-free photocatalysts for hydrogen evolution. A useful hypothesis must distinguish at least three coupled mechanisms: the dimensionality of the perovskite or perovskite-like host, the nuclearity and thickness of the earth-abundant cocatalyst, and the resulting charge-transfer and stability behavior. The Target is therefore not difficult to state; the difficulty is to design a Method that can identify which structural variable actually causes the improvement.

\paragraph{Observed limitation.}
MOOSE-Chem generates a plausible but conventional optimization hypothesis. Its proposal relies on work-function gradients, rapid thermal annealing, and closed-loop optimization. These elements are not wrong in isolation, but they do not resolve the central identification problem: if performance improves, the hypothesis cannot tell whether the gain comes from cocatalyst loading, annealing-induced morphology, interface energetics, or host dimensionality. GraphRAG makes a different but related error. It proposes a standard single-atom-versus-nanocluster comparison on carbon-nitride-like morphologies, but lacks a concrete strategy for selective deposition and size control. DeepScientist also remains close to a known size-dependent catalysis template and even invokes Schottky-style reasoning for single-atom sites, which weakens the physical interpretation.

\paragraph{Structured reasoning through Method recombination.}
SAHE addresses this limitation through the Method recombination operator. The parent hypothesis already aims to study lead-free hosts with earth-abundant cocatalyst domains, but its experimental route is not sufficiently diagnostic. Method recombination imports a top-down layered-perovskite route inspired by two-dimensional \(Ca_2Nb_3O_{10}\): solid-state synthesis, ion exchange, exfoliation, and controlled nanosheet thickness. This operator does not merely add another material. It creates an experimental axis along which host dimensionality can be varied while cocatalyst nuclearity and interface formation are controlled.

The resulting HSRC chain is more coherent because the operator changes the execution pathway while preserving the research objective and maintaining downstream consistency. Three-dimensional nanocrystals and two-dimensional nanosheets can be compared under matched cocatalyst regimes; ultrafast spectroscopy and electronic-structure calculations can test whether the proposed thickness-insensitive charge-transfer window is architecture-general or architecture-specific; the Result component can therefore state design rules rather than only report improved hydrogen evolution activity. This case illustrates operator-level controllability: Method recombination develops the under-identified part of the chain while leaving the Target stable.

\subsection{Recombining Strategy and Method for Synthesis-to-Device Coherence}

\paragraph{Task.}
The second case concerns low-temperature direct arylation polymerization (DArP) for donor-acceptor conjugated polymers. A strong hypothesis must connect synthesis, microstructure, and device function: low-temperature coupling should suppress branching and mis-coupling defects; reduced defects should produce more ordered backbones; and improved order should yield anisotropic transport in aligned films and organic devices.

\paragraph{Observed limitation.}
MOOSE-Chem treats the problem largely as an optimization platform. It introduces an over-engineered algorithmic search around polymerization conditions, but the chemical mechanism becomes secondary to the computational machinery. The proposal therefore does not explain how a change in catalytic conditions will be translated into fewer defects and then into better device anisotropy. GraphRAG retrieves a relevant photoredox direction, but the resulting hypothesis is essentially an incremental application of established metallaphotoredox chemistry to DArP. It lacks specific photocatalyst choices, mechanistic probes, and a way to benchmark whether the resulting polymer approaches intrinsic transport limits. DeepScientist is more concrete about dual catalysis, but it remains close to known small-molecule photoredox/Ni arylation transferred to step-growth polymerization, without a strong synthesis-to-device feedback principle.

\paragraph{Structured reasoning through crossover.}
SAHE performs crossover under the whole-dimension constraint described in the Methodology section. One parent contains a DArP-and-alignment workflow, but its Strategy is incremental. Another parent provides a stronger design principle: use small-molecule single crystals as intrinsic transport references for the corresponding polymer motifs. Through crossover restricted to a complete HSRC dimension, followed by consistency enforcement, SAHE constructs a hypothesis in which crystal-derived benchmarks guide polymer synthesis and device validation.

The resulting HSRC chain has a clearer dependency path. The Strategy defines a ``crystal-likeness'' criterion based on trap density, packing, mobility anisotropy, and energetic disorder. The Method then operationalizes this criterion: grow single-crystal analogues, measure intrinsic transport along crystallographic axes, quantify polymer defects by spectroscopy and structural probes, tune low-temperature DArP conditions, and finally test whether aligned polymer films approach the crystal-derived transport envelope. The Result is no longer a generic claim of greener synthesis; it becomes a falsifiable statement about whether defect-suppressed polymers can inherit transport behavior predicted from their crystalline analogues.

The control mechanism is the restriction of crossover to whole-dimension exchanges. A text-level crossover would tend to concatenate photoredox catalysis, machine learning, and device testing into a long proposal. SAHE instead applies crossover at the level of an entire HSRC dimension and then enforces Target--Strategy--Method--Result compatibility. This is why the final hypothesis reads as a causal research program rather than as a collection of relevant techniques.

\subsection{Using the Heuristic Component to Organize Module Stacking}

\paragraph{Task.}
The third case concerns solar nitrogen reduction in seawater. This problem is particularly vulnerable to superficial novelty: many generated ideas combine vacancy engineering, heterojunctions, quantum dots, conductive supports, and seawater operation, yet leave HER competition, false positives, catalyst degradation, and isotope-validated nitrogen sources insufficiently specified.

\paragraph{Observed limitation.}
GraphRAG produces a standard plasmonic hot-electron hypothesis with carbon quantum dots. The components are familiar and relevant, but the proposal does not explain how the mechanism overcomes the selectivity and validation problems that dominate nitrogen reduction. The HSRG + Eval (No SAHE) variant exposes a different limitation: evaluation-only refinement can make a proposal more detailed, but it still tends to stack trendy modules, such as ferroelectric effects, single-atom sites, tandem PEC structures, and photothermal elements, without a unifying mechanism. The HSRG + SAHE, w/o U variant is more experimentally organized, but without heuristic-guided fusion it falls back on familiar intermediate-band or upconversion motifs and does not provide a sufficiently high-level rule for why the architecture should control nitrogen reduction rather than merely improve light absorption.

\paragraph{Structured reasoning through heuristic-guided fusion.}
SAHE addresses this limitation through heuristic-guided fusion. The parent already contains a 1D TiO2 scaffold, vacancy-rich \(ZnIn_2S_4\), and transition-metal nitride quantum dots. The issue is not absence of materials detail; the issue is that these modules do not yet express a transferable design principle. Heuristic-guided fusion uses the Heuristic dimension as a control signal and steers the chain toward a more specific rule: sulfur-vacancy density and spatial distribution should be treated as control variables for band bending, interfacial resistance, electron trapping, and self-biased operation in the TiO2/\(TiO_{2-x}S_x\)/\(V_S\)-ZIS/TMN hierarchy.

Under this structured reasoning path, the Target, Strategy, Method, and Result become aligned. The Strategy is no longer ``combine multiple active components''; it is to use vacancy placement and lattice-matched oxide scaffolding to control charge extraction and suppress competing pathways. The Method now has a reason for operando spectroscopy, EIS, DFT, and isotope controls: each probe tests whether vacancy distribution and interfacial band bending actually govern selectivity and stability. The Result component can therefore make a mechanistic prediction about nitrogen reduction behavior rather than only promising higher ammonia yield.

This case clarifies the role of \(U\) in the main method. The Heuristic dimension is not used as an additional paragraph of inspiration. It is operationalized through heuristic-guided fusion, which regulates the joint evolution of the other HSRC dimensions. Removing it can still leave a feasible experimental design, but it weakens the operator-level mechanism that turns a complex architecture into a controlled hypothesis.

\subsection{Long-Horizon Structured Reasoning in Wastewater Advanced Oxidation}

\paragraph{Task.}
The fourth case concerns advanced oxidation processes for wastewater treatment. A credible hypothesis must jointly address visible-light utilization, radical generation, catalyst recovery, leaching control, fouling resistance, and long-term operation. These requirements create a strong test of controllability because improving one component often harms another.

\paragraph{Observed limitation.}
MOOSE-Chem proposes a brute-force multi-physics optimization strategy involving inverse design, nanophotonics, CVD, ALD, lithography, and curvature control. This is conceptually expansive but poorly matched to wastewater treatment: the fabrication route is too expensive and brittle for scalable deployment, and the computational stack substitutes optimization complexity for a new physical mechanism. GraphRAG retrieves a generic photo/electrocatalytic membrane direction, but the proposal remains a standard membrane-supported catalyst with familiar materials and limited validation detail. HSRG + Eval (No SAHE) is especially revealing: it stacks MXene, single atoms, Z-scheme transfer, up-conversion, and AI control, producing an apparently sophisticated but practically unscalable design. DeepScientist gives a more conventional plasma-photocatalysis plan, but the mechanism is a standard synergy between plasma bubbles and photocatalysts rather than a deeper solution to fouling, regeneration, and energy cost.

\paragraph{Structured reasoning through an operator sequence.}
The final SAHE hypothesis is produced through a multi-step operator sequence: Strategy transplant, heuristic-guided fusion, Method recombination, and crossover. The sequence is interpretable because each operator has a defined reasoning scope with respect to the HSRC chain. Strategy transplant changes the design principle; heuristic-guided fusion introduces a transferable rule for balancing activity and stability; Method recombination grounds that rule in an implementable experimental route; crossover restricted to whole-dimension exchanges then aligns the final Strategy with the rest of the chain.

The resulting hypothesis does not simply add more wastewater-treatment modules. It links intermittent plasma regeneration, photoelectrocatalytic membrane operation, and graded heterojunction design into a coherent mechanism: fouling and deactivation are treated as dynamic states that can be periodically reset, while the catalyst architecture maintains visible-light-driven radical generation and charge separation. The Method component specifies why synthesis, membrane construction, plasma operation, leaching tests, and long-cycle validation are needed; the Result component follows from this mechanism by predicting not only removal efficiency, but also fouling resistance, regeneration behavior, and operational stability.

This case demonstrates long-horizon credit assignment. In a free-form generation pipeline, the final proposal could be judged as better, but the source of the improvement would remain opaque. In SAHE, each improvement is attached to a dimension-aware operator over the HSRC chain. The trace explains whether the gain came from Strategy transplant, heuristic-guided fusion, Method recombination, crossover, or cross-component consistency enforcement.

\subsection{Summary}

The four cases make the controllability claim concrete. GraphRAG often retrieves relevant entities or directions, but because it does not organize evidence around the HSRC representation, the generated hypotheses remain generic or under-specified. MOOSE-Chem often produces detailed and domain-relevant proposals, but its text-level evolution can substitute optimization complexity for mechanistic control. HSRG + Eval (No SAHE) can increase surface coherence, but without population-based dimension-aware evolution it often preserves the same conceptual limitation. HSRG + SAHE, w/o U can produce feasible methods, but it loses the high-level guidance needed to convert a complex architecture into a transferable design principle.

By contrast, HSRG + SAHE uses operators whose scopes are organized by HSRC dimensions. Target-preserving Method recombination improves experimental identifiability; crossover aligns synthesis, mechanism, and validation when restricted to whole-dimension exchanges; heuristic-guided fusion turns module stacking into mechanism-driven design; and long-horizon operator traces make the source of improvement auditable. These cases therefore support the main argument: structured reasoning improves hypothesis generation not only by changing endpoint quality, but by making hypothesis formulation and optimization explicit through component-aware operators.


\section{Detailed Case Studies of Mechanism-Level Reasoning}
\label{app:case_studies_hsrg}

This appendix provides a detailed qualitative analysis of three representative cases in which \textsc{HSRG + SAHE} preserves the core scientific mechanism of the target problem more closely than the comparison methods. The goal is not merely to showcase strong generations, but to examine how structured retrieval and evolution support reasoning at the level of solution principles rather than surface-level topic similarity.

The selected cases provide clear contrasts in mechanism-level reasoning and cover three distinct scientific regimes: (a) semiconductor heterojunction design, (b) photocatalytically generated catalytic sites at a rectifying interface, and (c) insulating-polymer-mediated interfacial charge-transport control.

\subsection{Case Selection Summary}
\label{app:case_selection_summary}

\begin{table*}[t]
\centering
\small
\begin{tabular}{p{5.3cm}cp{6.0cm}}
\toprule
Case & \textsc{HSRG + SAHE} Overall & Main Contrast with Competing Methods \\
\midrule
CdS-based S-scheme photocatalysts for efficient photocatalysis & 8.50 & Competing methods generally reduce the solution to a generic Type-II or broad heterojunction design \\
Photogenerated Lewis/Br{\o}nsted acid sites at the pCN/MXene interface & 8.25 & Competing methods generally replace the light-driven interfacial mechanism with shielding or regeneration strategies \\
Insulating polymer interface for steering photoredox catalysis & 7.75 & Competing methods preserve the high-level goal but adopt a different transport-control mechanism \\
\bottomrule
\end{tabular}
\caption{Three representative cases used for mechanism-level qualitative analysis.}
\label{tab:case_selection_summary}
\end{table*}

\subsection{Case 1: CdS-Based S-Scheme Photocatalysts}
\label{app:case1_s_scheme}

\paragraph{Original problem.}
The original benchmark question asks for a photocatalytic design that can jointly improve broadband absorption, charge separation, and long-term operational stability for environmental and energy applications. The key difficulty is not simply to ``use a heterojunction,'' but to find a mechanism that prevents rapid carrier recombination while preserving strong redox capability under realistic operating conditions.

\begin{quote}
\small
Despite significant progress in photocatalytic technology, current systems continue to face fundamental limitations in achieving practical efficiency and stability for widespread environmental and energy applications. The central challenge lies in developing photocatalytic materials that can simultaneously meet multiple performance requirements under operational conditions. These materials must demonstrate exceptional light absorption across a broad spectral range while maintaining sufficient charge separation efficiency to prevent rapid recombination of photogenerated carriers. Furthermore, they require robust resistance to photochemical degradation during prolonged operation, which remains a major bottleneck for practical deployment.
\end{quote}

\paragraph{Ground-truth solution.}
The ground-truth paper, \emph{Perspective on CdS-based S-scheme photocatalysts for efficient photocatalytic applications: Characterisation techniques and optimal semiconductor coupling}, identifies the central solution as \emph{constructing CdS-based \mbox{S-scheme} heterojunctions by pairing CdS with suitable semiconductors}. The crucial point is that the solution is not any generic multi-component photocatalyst, nor a broad charge-separation platform. Instead, it is a specific heterojunction paradigm in which the \mbox{S-scheme} interface preserves strong reduction/oxidation power while spatially separating charges more effectively than conventional Type-II designs.

\paragraph{Mechanism preserved by \textsc{HSRG + SAHE}.}
The \textsc{HSRG + SAHE} solution does \emph{not} copy the CdS material system verbatim. Instead, it proposes a broadband, operationally stable photocatalyst based on an interface- and band-engineered organic--inorganic hybrid stack, with the explicit goal of decoupling light management from charge separation and catalytic turnover. The proposal preserves the \emph{core scientific strategy}: interfacial/band-structure engineering is used to control directional charge separation and stabilize photocatalytic performance. In other words, \textsc{HSRG + SAHE} abstracts the mechanism-level principle from the problem and re-instantiates it in a novel architecture.

\paragraph{What the baselines do instead.}
The contrasting methods largely fail for one of three reasons. \textsc{MOOSE} drifts upward to an autonomous hardware-in-the-loop discovery platform, which is scientifically plausible but no longer solves the problem through the same heterojunction mechanism. \textsc{GraphRAG} and \textsc{NoEvolution} both remain in the broad family of heterojunctions, but collapse the mechanism into generic band alignment or Type-II designs, thereby missing the specific \mbox{S-scheme} logic that is central to the ground truth. \textsc{RAG+SAHE} and \textsc{DeepScientist} shift toward metrology or characterization-centric frameworks, which may be useful supporting tools but are not themselves the target solution. \textsc{HSRG+one shot} and \textsc{HSRG + SAHE, w/o U} generate reasonably sophisticated photocatalyst concepts, yet the mechanism changes from an intrinsic \mbox{S-scheme} heterojunction into donor--acceptor or gated-device formulations. These alternatives preserve topic similarity but not the decisive physical principle.

\begin{table*}[t]
\centering
\small
\begin{tabular}{p{2.1cm}cp{5.0cm}p{6.2cm}}
\toprule
Method & Overall & Candidate solution (concise) & Mechanism-level comparison with the ground truth \\
\midrule
\textsc{HSRG + SAHE} & 8.50 & Interface- and band-engineered broadband photocatalyst using a multi-terminal organic--inorganic hybrid architecture & Preserves the core idea that interfacial band engineering should directly regulate directional charge separation and operational stability \\
\textsc{MOOSE} & 5.75 & Hardware-in-the-loop inverse-design platform for multi-material photocatalyst discovery & Moves to search automation rather than the required heterojunction mechanism \\
\textsc{GraphRAG} & 5.25 & Generic heterojunction/band-alignment answer & Remains at the level of broad heterojunction intuition rather than the specific \mbox{S-scheme} mechanism \\
\textsc{RAG+SAHE} & 6.62 & AlGaN/SiC-based wide-spectrum photocatalytic-electronic platform with strong operando sensing & Converts the problem into a metrology-centric design and does not preserve the target solution form \\
\textsc{HSRG+one shot} & 5.00 & Mesoporous ternary-metal LDH network with plasmonic and protective components & Uses a materially plausible photocatalyst, but the central mechanism is not \mbox{S-scheme} charge transfer \\
\textsc{HSRG + SAHE, w/o U} & 6.88 & Gated organic--inorganic device architecture for broadband photocatalysis & Keeps the high-level target but switches to a different transport-control mechanism \\
\textsc{HSRG + Eval (No SAHE)} & 7.00 & Self-healing broadband photocatalytic platform with upconversion and single-atom sites & Defaults to a generic Type-II style multi-component design rather than the ground-truth mechanism \\
\textsc{DeepScientist} & 5.38 & Optical-filtering and ML-enabled characterization route & Supports analysis rather than proposing the target material-level mechanism \\
\bottomrule
\end{tabular}
\caption{Method-level comparison for the CdS-based \mbox{S-scheme} case.}
\label{tab:case1_methods}
\end{table*}

\paragraph{Interpretation.}
This case illustrates an important distinction between \emph{topic matching} and \emph{mechanism matching}. Nearly every baseline can produce a visually reasonable photocatalyst proposal. However, \textsc{HSRG + SAHE} most closely maintains the specific interfacial charge-transfer logic expressed by the ground truth.

\subsection{Case 2: Photogenerated Lewis/Br{\o}nsted Acid Sites at a pCN/MXene Interface}
\label{app:case2_dual_acid}

\paragraph{Original problem.}
The second problem concerns water-tolerant solid acid catalysis for industrially important acid-catalyzed reactions such as esterification and ketalization. The central challenge is that water produced as a byproduct rapidly deactivates conventional solid acids through poisoning or acid-site loss. The question is therefore how to construct a catalyst that \emph{maintains} catalytically useful acid functionality under wet operating conditions.

\begin{quote}
\small
In industrial-scale chemical processes such as fine chemicals production, oil refining, and biomass conversions, acid-catalyzed reactions including esterification, dehydration, ketalization, and condensation are essential for synthesizing valuable products. These reactions traditionally rely on mineral acids, which pose environmental and safety concerns. Solid acid catalysts are therefore attractive alternatives, but their adoption is impeded by a critical obstacle: the water generated during reaction rapidly deactivates the catalyst by destroying or poisoning the acid sites.
\end{quote}

\paragraph{Ground-truth solution.}
The ground-truth paper, \emph{Photogenerated Lewis and Bronsted Acid Sites at the pCN/MXene Interface for Synergistic Acid Catalysis}, solves this problem using a rectifying 2D/2D heterointerface between semiconductive carbon nitride and metallic MXene. Under illumination, the pCN side generates protons that behave as Lewis acid species, while the MXene side becomes susceptible to \mbox{Ti$^{3+}$}-type Br{\o}nsted acid generation. The core solution is therefore \emph{light-driven, interfacial, in-situ generation of dual acid sites}, not merely hydrophobic protection or periodic regeneration.

\paragraph{Mechanism preserved by \textsc{HSRG + SAHE}.}
The \textsc{HSRG + SAHE} proposal again does not mimic the paper literally. Instead, it constructs an energy-driven solid-acid catalyst--reactor platform whose central goal is to maintain active acid-site density under water-rich conditions. It preserves the \emph{dynamic acid-site maintenance} principle: catalytic activity is sustained through an energy-coupled mechanism rather than passive site shielding. This is a strong example of abstraction at the right level: the solution does not need to clone the exact pCN/MXene interface, but it preserves the deeper scientific idea that active acid functionality is generated or maintained \emph{in situ} through a dynamic process.

\paragraph{What the baselines do instead.}
The comparison methods cluster into two patterns. The first pattern is \emph{hydrophobic shielding}: several baselines try to protect acid sites from water by designing more water-repellent pores or shells. The second is \emph{external regeneration}: other baselines periodically regenerate or electrochemically restore activity after water has already caused degradation. Both directions are reasonable, but neither captures the specific ground-truth mechanism of continuous light-driven interfacial acid-site formation. Thus the baselines tend to solve a neighboring problem---acid-site preservation in general---rather than the benchmark's actual mechanism-level solution.

\begin{table*}[t]
\centering
\small
\begin{tabular}{p{2.1cm}cp{5.0cm}p{6.2cm}}
\toprule
Method & Overall & Candidate solution (concise) & Mechanism-level comparison with the ground truth \\
\midrule
\textsc{HSRG + SAHE} & 8.25 & Energy-driven solid-acid catalyst--reactor platform with persistent acid-site maintenance under wet conditions & Preserves the key principle that acid functionality must be dynamically maintained rather than statically protected \\
\textsc{MOOSE} & 6.25 & Self-protecting dual-acid voxel design with active regeneration & Uses regeneration and protection, but not the light-driven interfacial in-situ generation central to the ground truth \\
\textsc{GraphRAG} & 3.75 & Hydrophobic shielding style answer & Replaces the interfacial photocatalytic mechanism with passive protection \\
\textsc{RAG+SAHE} & 6.25 & Peptidic solid-acid catalyst mimicking hydration-tolerant biological motifs & Solves water tolerance through biomimetic shielding/stability, not through interfacial photogeneration of acid sites \\
\textsc{HSRG+one shot} & 4.50 & Water-repellent mesoporous solid acid with fluorinated shielding layer & Shifts to passive water exclusion rather than dynamic in-situ site generation \\
\textsc{HSRG + SAHE, w/o U} & 6.75 & Electrochemically and ohmically regenerable acid reactor & Keeps the dynamic principle, but the mechanism becomes regeneration after deactivation rather than light-driven interfacial site formation \\
\textsc{HSRG + Eval (No SAHE)} & 6.88 & Electrochemically regenerable acid platform with controlled polarization & Pursues a similar broad goal through a different scientific mechanism \\
\textsc{DeepScientist} & 4.25 & Water-tolerant solid acid with hydrophobic modification and bimetallic promoters & Focuses on removing or tolerating water rather than the ground-truth interfacial photo-switching mechanism \\
\bottomrule
\end{tabular}
\caption{Method-level comparison for the pCN/MXene dual-acid-site case.}
\label{tab:case2_methods}
\end{table*}

\paragraph{Interpretation.}
This case is especially valuable because many alternative proposals appear superficially convincing. If one considers only plausibility or engineering detail, several baselines look competitive. However, once the analysis is tied to the ground truth, the difference becomes sharp: \textsc{HSRG + SAHE} most closely preserves the benchmark's central scientific \emph{logic of operation}, namely that the catalyst should continuously create or maintain active acid sites through an interfacial energy-driven process.

\subsection{Case 3: Insulating Polymer Interface for Steering Photoredox Catalysis}
\label{app:case3_polymer_interface}

\paragraph{Original problem.}
The third problem concerns precise control of charge transport in photoredox catalysis. The benchmark asks for a strategy that suppresses ultrafast electron--hole recombination and creates more controllable carrier pathways without sacrificing catalytic activity. The difficulty lies in going beyond the generic statement ``improve charge separation'' and identifying a physically grounded mechanism for doing so.

\begin{quote}
\small
Despite significant advances in photoredox catalysis for applications such as solar energy conversion, selective organic transformation, and CO$_2$ reduction, achieving precise and tunable charge transport remains a fundamental challenge. The core issue stems from the ultra-fast recombination of photogenerated charge carriers, which severely limits the efficiency and stability of photocatalytic systems. This rapid recombination prevents the effective utilization of charges in driving desired chemical reactions, thereby constraining overall performance.
\end{quote}

\paragraph{Ground-truth solution.}
The ground-truth paper, \emph{Maneuvering Charge Transport via Insulating Polymer Interface for Steering Photoredox Catalysis}, proposes an insulating polyelectrolyte coating on transition-metal chalcogenides. The decisive mechanism is not just ``use a polymer'' or ``use an interface,'' but rather \emph{electrostatic self-assembly of an insulating polymer that extends charge lifetime and directs interfacial carrier transport}. The key concept is therefore a polymer-mediated transport-control interface that actively suppresses recombination.

\paragraph{Mechanism preserved by \textsc{HSRG + SAHE}.}
The \textsc{HSRG + SAHE} answer preserves this logic at a mechanism level. It proposes polymer-mediated interfacial engineering explicitly aimed at spatial charge separation and recombination suppression. Although the exact material stack differs from the published ground truth, the candidate still reasons in the relevant scientific vocabulary: the interface is used not as passive encapsulation, but as an active transport-control layer that shapes carrier pathways and lifetime.

\paragraph{What the baselines do instead.}
This case shows a particularly interesting contrast: many baselines remain close in topic while adopting a different mechanism. \textsc{MOOSE} proposes nanofabricated dielectric tunneling slots; \textsc{GraphRAG} moves toward inorganic heterojunctions with ALD; \textsc{RAG+SAHE} proposes graded perovskite tandem junctions; \textsc{NoEvolution} introduces piezo-phototronic strain tuning. All of these methods are creative and technically sophisticated, but they do not preserve the ground truth's central idea of insulating-polymer electrostatic self-assembly. Hence, this case illustrates that addressing the same bottleneck does not necessarily entail following the same scientific solution principle.

\begin{table*}[t]
\centering
\small
\begin{tabular}{p{2.1cm}cp{5.0cm}p{6.2cm}}
\toprule
Method & Overall & Candidate solution (concise) & Mechanism-level comparison with the ground truth \\
\midrule
\textsc{HSRG + SAHE} & 7.75 & Polymer-mediated interfacial engineering for spatial charge separation and recombination suppression & Preserves the interface-as-transport-controller logic of the ground truth \\
\textsc{MOOSE} & 6.88 & Dielectric-slot tunneling channels for separated carrier extraction & Targets the same bottleneck, but changes the mechanism from electrostatic self-assembly to nanofabricated tunneling \\
\textsc{GraphRAG} & 5.50 & Inorganic heterojunction/ALD-style charge-transport engineering & Keeps the broad theme while replacing the polymer-mediated mechanism \\
\textsc{RAG+SAHE} & 6.00 & Perovskite bandgap grading and tandem-inspired transport separation & Substitutes a different solution family for the benchmark's interfacial polymer strategy \\
\textsc{HSRG+one shot} & 5.25 & Conductive orthogonal transport pathways with TMD/graphene/polymer stack & Uses conductive pathways rather than insulating-polyelectrolyte electrostatic self-assembly \\
\textsc{HSRG + SAHE, w/o U} & 5.62 & Asymmetric nanochannel gating with photoresponsive polymer units & Retains interface sophistication, but the mechanism becomes gating/rectification rather than the ground-truth polymer coating principle \\
\textsc{HSRG + Eval (No SAHE)} & 6.50 & Piezo-phototronic programmable photocathode with strain-tunable pathways & Re-poses the task as strain-controlled transport modulation \\
\textsc{DeepScientist} & 5.00 & Ferroelectric/2D semiconductor heterostructure for strain-responsive charge transport & Addresses the broad task through a different interfacial mechanism \\
\bottomrule
\end{tabular}
\caption{Method-level comparison for the insulating-polymer-interface case.}
\label{tab:case3_methods}
\end{table*}

\paragraph{Interpretation.}
This case shows why aggregate quality scores alone do not fully characterize scientific alignment. Several baselines achieve moderate-to-high Overall scores because they are well-structured and technically plausible, yet they adopt a different \emph{mechanism family}. \textsc{HSRG + SAHE} stands out by preserving the transport-control principle that defines the ground-truth solution.

\subsection{Cross-Case Takeaways}
\label{app:cross_case_takeaways}

Across all three cases, the same pattern emerges. Competing methods often succeed at \emph{problem framing}: they identify the right application domain, the right bottleneck, and the right family of performance metrics. However, they frequently fail at \emph{mechanism preservation}. That is, they replace the ground-truth solution with a neighboring but scientifically distinct design pattern: generic heterojunctions instead of \mbox{S-scheme} charge transfer, hydrophobic shielding instead of interfacial dual-acid-site generation, or nanofabricated tunneling structures instead of insulating-polymer electrostatic self-assembly.

By contrast, \textsc{HSRG + SAHE} appears to operate at a more useful abstraction level. It does not simply copy material names or paper-specific implementations. Nor does it collapse into topic-level paraphrase. Instead, it more reliably retains the benchmark's central \emph{solution logic}: what must be controlled, through which physical or chemical mechanism, and why that mechanism is decisive for the original problem. This observation provides a qualitative explanation for its stronger multi-dimensional evaluation results.

More broadly, these case studies suggest that evaluation by generic plausibility alone is insufficient for research-idea generation. A system can generate high-quality-looking proposals and still fail to recover the actual scientific answer structure. The appendix cases therefore support the main claim of the paper: the advantage of \textsc{HSRG + SAHE} is not only that it generates stronger ideas in the abstract, but that it more faithfully preserves the core mechanism of the ground-truth scientific solution.


\end{document}